%% file: main.tex
\documentclass[letterpaper]{article}
\usepackage[preprint]{aaai2027}
\usepackage[hyphens]{url}
\usepackage{graphicx}
\usepackage{natbib}
\usepackage{caption}
\usepackage{booktabs}
\usepackage{multirow}
\usepackage{colortbl}
\usepackage{tabularx}
\usepackage{needspace}
\usepackage{dblfloatfix}
\usepackage{amsmath,amssymb}
\usepackage{placeins}
\usepackage{algorithm}
\usepackage{algpseudocode}
\usepackage{fvextra}
\usepackage{tikz}
\usepackage{etoolbox}
\definecolor{rtpshade}{gray}{0.94}
\definecolor{capacityblue}{RGB}{0,92,150}
\definecolor{paradoxshade}{RGB}{235,245,252}
\definecolor{paradoxborder}{RGB}{161,195,219}
\newcommand{\paradoxbox}[1]{%
  \par\addvspace{5pt}\nointerlineskip
  \hbox{%
    \begin{tikzpicture}
    \node[
      draw=paradoxborder,
      fill=paradoxshade,
      rounded corners=4.5pt,
      line width=0.45pt,
      inner xsep=8pt,
      inner ysep=8pt,
      text width=\dimexpr\columnwidth-17pt\relax,
      align=justify
    ] {#1};
    \end{tikzpicture}%
  }%
  \addvspace{5pt}\nointerlineskip
}
\input{metadata/title}
\input{metadata/authors}

\renewenvironment{abstract}{%
  \centerline{\bfseries Abstract}%
  \vspace{0.5ex}%
  \small\noindent\ignorespaces
}{\par\smallskip}

\begin{document}
\setcounter{dbltopnumber}{1}
\input{sections/main_body}
\setcounter{dbltopnumber}{2}
\clearpage
\input{metadata/acknowledgments}
\bibliography{rtp_references}
\clearpage
\appendix
\setcounter{table}{0}
\setcounter{figure}{0}
\setcounter{equation}{0}
\setcounter{algorithm}{0}
\renewcommand{\thetable}{A\arabic{table}}
\renewcommand{\thefigure}{A\arabic{figure}}
\renewcommand{\theequation}{A\arabic{equation}}
\renewcommand{\thealgorithm}{A\arabic{algorithm}}
\input{appendices/technical_appendix}
\end{document}

%% file: metadata/title.tex
\title{RTP: Recall Then Prune for the Recall--Interference Paradox in High-Resolution MLLMs}

%% file: metadata/authors.tex
\makeatletter
\newcommand{\rtpPatchCoFirstFootnote}{%
  \patchcmd{\@maketitle}
    {These authors contributed equally.}
    {These authors are co-first authors.}
    {}
    {\PackageError{rtp-arxiv}{Could not set the co-first author footnote}
      {Check the equal-contribution text in the bundled AAAI template.}}%
}
\rtpPatchCoFirstFootnote
\rtpPatchCoFirstFootnote
\makeatother

\author{
Enzhao Li\textsuperscript{\rm 1}\equalcontrib,
Xing Wang\textsuperscript{\rm 2}\equalcontrib,
Yan Kou\textsuperscript{\rm 2},
Zongben Xu\textsuperscript{\rm 1}\corresponding
}
\affiliations{
\textsuperscript{\rm 1}School of Mathematics and Statistics, Xi'an Jiaotong University\\
\textsuperscript{\rm 2}School of Computer Science and Technology,\\
Faculty of Electronic and Information Engineering, Xi'an Jiaotong University\\
Xi'an 710049, China\\
ezli@stu.xjtu.edu.cn, zbxu@mail.xjtu.edu.cn
}

%% file: sections/main_body.tex
\maketitle
\begin{figure*}[t]
\centering
\includegraphics[width=.99\textwidth]{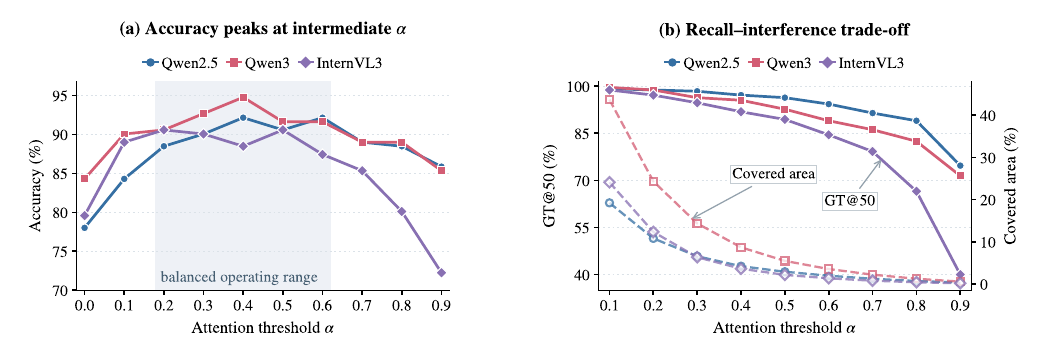}
\caption{Candidate recall and interference under a frozen attention-only
localizer on V*.
The same purified, smoothed maps are thresholded at $\alpha=0.0,\ldots,0.9$ and
decoded from LPD alone. (a) Accuracy peaks at non-extreme thresholds.
(b) Solid lines (left axis) show GT@50; dashed lines (right axis) show
covered image area. Panel~(b) omits the full-image $\alpha=0$ point.
Colors denote Qwen2.5-VL-7B, Qwen3-VL-8B, and InternVL3-8B.}
\label{fig:alpha-paradox}
\end{figure*}

\begin{figure*}[t]
\centering
\includegraphics[width=.93\textwidth]
  {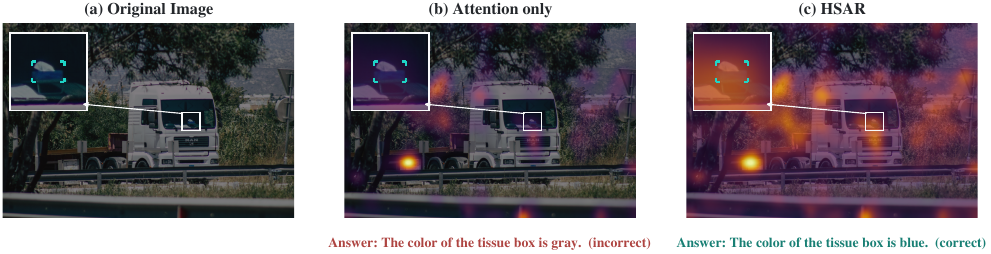}\\[1.5mm]
\includegraphics[width=.93\textwidth]{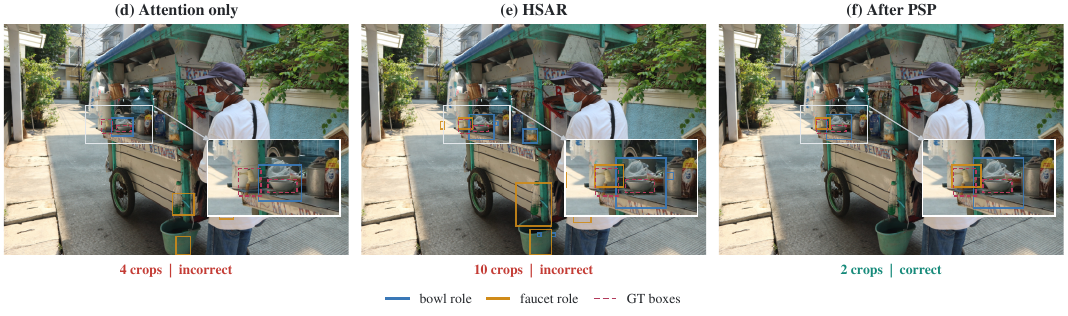}
\caption{Two-stage evidence on InternVL3-8B and V*. \textbf{(a--c)} Hidden-state
support restores the missed tissue box. \textbf{(d--f)} Attention misses the
faucet; HSAR covers both roles but remains wrong with 10 crops; PSP retains 2
and answers correctly. Blue/orange boxes denote roles; dashed red denotes GT.}
\label{fig:qualitative}
\end{figure*}

\begin{figure*}[t]
\centering
\includegraphics[width=.99\textwidth]{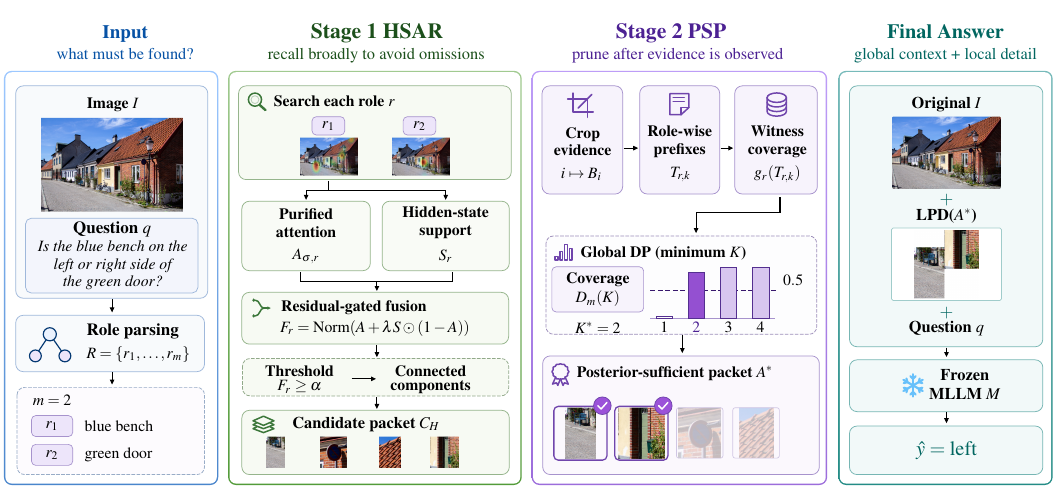}
\caption{RTP mechanism. HSAR adds hidden-state support at weak
attention locations to generate candidates $C_H$. PSP scores crops,
builds role-wise evidence prefixes, and uses dynamic programming to select
the smallest subset $A^\star$ satisfying joint posterior coverage.
Final decoding uses the original image and rendered packet.
The example uses Qwen3-VL-8B on V*. DP bar heights are schematic,
with the open marker at $K=1$ denoting zero joint coverage.}
\label{fig:rtp-pipeline}
\end{figure*}

\begin{figure*}[t]
\centering
\includegraphics[width=.99\textwidth]{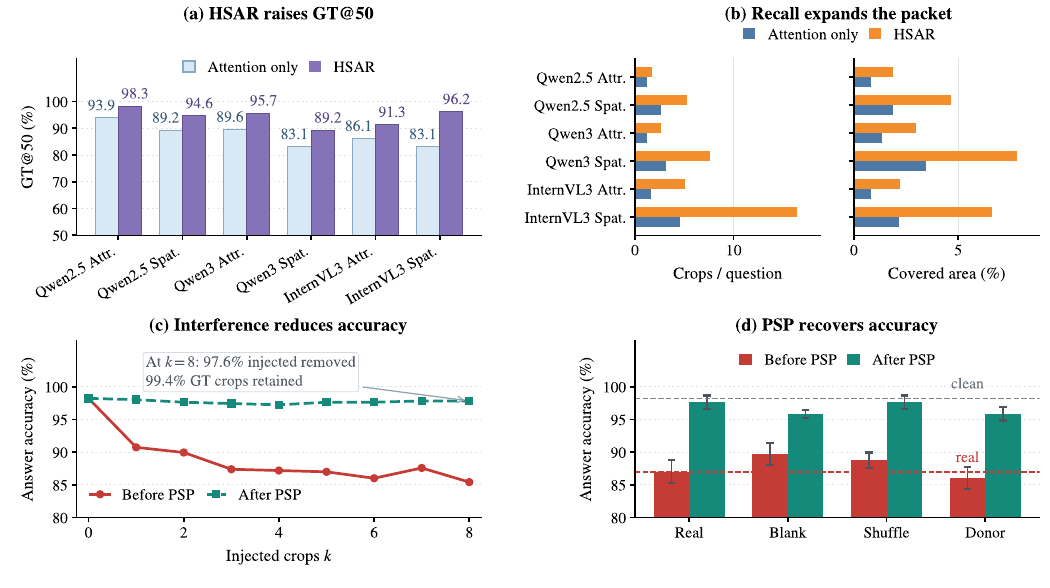}
\caption{Evidence for the recall--interference trade-off on V*. (a--b) HSAR raises GT@50 but
increases crop count and covered area. (c) Both curves use the same clean
baseline at $k=0$. PSP removes most distractors while retaining nearly all GT
crops.
(d) Fixed slots vary only in pixels: real, blank, patch-shuffled, or
layout-matched donor crops. Panels (c--d) show three-seed means and (d) adds
standard deviations in percentage points.
Panels (a--b) use all 191 questions and 245 available GT boxes.}
\label{fig:motivation}
\end{figure*}

\begin{abstract}
Fine-grained reasoning in high-resolution images requires multimodal large
language models (MLLMs) to locate small, question-relevant regions without
overwhelming the final decoder. When a single relevance threshold controls
both region discovery and crop selection, recovering more evidence also
admits additional visual content. Threshold sweeps and fixed-evidence
experiments reveal a recall--interference trade-off: restrictive selection
can miss relevant regions, whereas permissive selection can introduce redundant
or irrelevant crops that reduce answer accuracy. We call this the
recall--interference paradox and propose RTP (Recall Then Prune), a
training-free two-stage method for frozen white-box MLLMs.
Hidden-State-Assisted Recall (HSAR) combines purified role-conditioned
attention with multi-layer hidden-state similarity to recover regions
missed by attention alone. Posterior-Sufficient Pruning (PSP) scores each
crop in isolation and selects the smallest subset satisfying a joint
evidence criterion under a finite-witness model. In our evaluation, RTP
improves overall accuracy over HiDe in all nine backbone--benchmark settings on V* and
HR-Bench at 4K/8K, and fixed presets transfer to the evaluated multiple-choice subsets
of ZoomBench and TreeBench. With Qwen3-VL-8B, RTP reaches 95.3\% on V*,
82.8\% on HR-Bench-4K, and 81.5\% on HR-Bench-8K, improving direct answering
by 12.0, 5.6, and 8.9 percentage points, respectively. On V*, PSP removes 45.9\%--70.0\% of HSAR crops before final decoding.
Fixed-evidence interventions further show that pruning recovers accuracy even
when the target crops are already available.
\end{abstract}

\begin{links}
  \link{Code}{https://github.com/enlumia/RTP}
\end{links}

\section{Introduction}
High-resolution questions are often decided by a small object, a subtle
attribute, or a relation between distant entities. Multimodal large
language models (MLLMs) can struggle to represent such evidence at a usable scale
\citep{xu2024llavauhd,zhang2026llavauhdv2,luo2025feast}. Visual-search methods
therefore retrieve and enlarge promising regions
\citep{wu2024vstar,zhang2025vicrop,li2025dyfo,shen2025zoomeye}. When one threshold
determines both the candidate regions and the crops used for answering,
finding more evidence also changes the answerer's input.

\paradoxbox{%
\textbf{Recall--Interference Paradox.} Broadening the candidate set
can recover regions that would otherwise be missed. When the additional
candidates are passed to the answerer, however, redundant or irrelevant visual
content can interfere with decoding. The same relaxation can therefore improve
coverage while reducing answer accuracy.}

Figure~\ref{fig:alpha-paradox} isolates this trade-off on frozen attention maps.
We vary only the component threshold $\alpha$ on HiDe-style purified maps
\citep{liu2026hide} and decode from the Layout-Preserving Decoupling
(LPD) rendering alone. LPD enlarges local
details while preserving their source-image layout; this diagnostic therefore
isolates the thresholded evidence. Across all three backbones, accuracy
peaks at intermediate thresholds: low $\alpha$ retains high GT@50 but covers
much more of the image, whereas high $\alpha$ loses annotated objects.
Figure~\ref{fig:qualitative} shows both failure modes. Attention misses the
tissue box in the first example; in the second, HSAR covers both relation
roles, and PSP reduces the packet from 10 crops to 2, changing the
prediction to the correct answer.
With the GT crops held fixed, adding distractors reduces accuracy.
PSP recovers most of this loss by filtering the added crops
(Figure~\ref{fig:motivation}c--d).

These observations motivate separate decisions for candidate generation and
crop selection. \textbf{RTP} (\textbf{R}ecall \textbf{T}hen \textbf{P}rune)
uses \textbf{HSAR} (Hidden-State-Assisted Recall) to combine routed attention
with hidden-state similarity and generate a role-conditioned candidate set
$C_H$. \textbf{PSP} (Posterior-Sufficient Pruning) scores these crops in isolation.
It models the unknown evidence for each role as a finite witness set and selects
the smallest subset $A^\star$ meeting a joint posterior-coverage criterion.
For relation questions, the packet must support all participating entities;
joint coverage makes this requirement part of the crop-selection decision.

Our contributions are:
\begin{itemize}
\item We document a trade-off between candidate recall and crop interference
  using threshold sweeps and frozen-evidence interventions.
\item We introduce RTP, which separates role-conditioned candidate generation
  from minimum-cardinality crop selection under a finite-witness posterior.
\item We evaluate RTP on three frozen backbones and test fixed configurations
  on two additional datasets; controlled comparisons establish gains from
  candidate recovery, crop scoring, and evidence selection.
\end{itemize}

\section{Related Work}
\paragraph{Crop-based visual localization.}
High-resolution MLLMs make local detail available through multi-view,
hierarchical, or mixture-of-resolution representations
\citep{xu2024llavauhd,zhang2026llavauhdv2,luo2025feast}, while grounding systems
expose regions through coordinates, masks, or visual prompts
\citep{peng2024kosmos2,you2024ferret,guo2024regiongpt,cai2024viplava}.
ViCrop localizes via attention or gradient saliency \citep{zhang2025vicrop},
and HiDe purifies question-token attention before layout-preserving
composition \citep{liu2026hide}. FOCUS uses visual--text similarity in the
value cache to propose regions and ranks them by target-existence confidence
\citep{zhong2025focus}. It can retain the top region per target or multiple
regions above a confidence threshold. DC$^2$ partitions and merges
high-resolution patches \citep{wang2025dcc}. RAP uses retrieval scores and
model confidence to choose how many crops to fuse \citep{wang2025rap}.
RTP uses a joint finite-witness criterion to select the smallest sufficient
packet from fixed role-tagged candidates. Grounded traces and graph prompts
expose region relations \citep{wang2026treevgr,frisoni2026graphofmark};
hallucination and distraction studies examine answer reliability
\citep{li2023pope,leng2024vcd,huang2024opera,liu2026distractions}.

\paragraph{Visual search and re-focusing.}
Iterative visual search retrieves evidence through successive region
decisions. V* uses guided search \citep{wu2024vstar}, ZoomEye traverses an
image tree \citep{shen2025zoomeye}, and DyFo combines visual experts with
Monte Carlo tree search \citep{li2025dyfo}. BVS updates an attention-derived
prior through Bayesian search \citep{li2026bvs}, while hierarchical and
active search refine the regions to inspect
\citep{li2026deepscan,wang2026activescope,li2026cvsearch}.
Another line of work learns re-focusing or visual interaction policies:
Look-Back learns to re-focus during reasoning \citep{yang2026lookback},
LOCUS internalizes local cues during training while retaining the standard
image--question interface at inference \citep{tao2026locus}, and pixel-space
reasoning learns multi-step interactions
\citep{wang2025pixelreasoner,wang2025simpleo3,lai2025minio3}.
RTP generates role-tagged candidates from internal representations and
selects among them using isolated observations and a joint coverage
constraint.

\paragraph{Token reduction versus evidence pruning.}
FastV, SparseVLM, and VisionDrop reduce visual tokens through attention-based
pruning, text-guided sparsification, and progressive visual-only pruning,
respectively
\citep{chen2024fastv,zhang2025sparsevlm,xu2026visiondrop}; GlobalCom$^2$,
VisionZip, and LLaVA-PruMerge use global guidance or redundancy-aware merging
\citep{liu2026globalcom2,yang2025visionzip,shang2025llavaprumerge}. These methods
operate on the internal embedding sequence to reduce inference cost. PSP selects
rendered, role-tagged crops before final decoding; token retention and crop
selection therefore act on different representations.

\section{Method}
\subsection{Overview}
Given an image $I$, a multiple-choice question $q$, and a frozen white-box
MLLM $M$, RTP first parses the question stem without answer choices into
ordered visual roles $R=\{r_1,\ldots,r_m\}$: one target for an attribute
question or the participating entities for a relation question
(Figure~\ref{fig:rtp-pipeline}). HSAR uses $(I,q,M)$ to generate the
role-tagged candidate set $C_H$, which PSP scores crop by crop in isolation.
Unary observations use the question and answer choices to assess answer
support; multi-role observations test whether the specified role is visible.
PSP selects the smallest subset $A^\star$ satisfying the joint evidence
criterion. The model then answers greedily from the original image and the
rendered subset.

\subsection{HSAR: Hidden-State-Assisted Recall}
HSAR aims to recover evidence missed by the attention localizer.
\paragraph{Purified attention.}
We adapt HiDe's attention purification \citep{liu2026hide} to role-wise
aggregation. For role
$r$, the search prompt yields its content tokens $T_r$ and a visual
attention map $a_j$ for each token $j$. Let
$\widetilde a_j=\operatorname{Norm}(G_\sigma\ast a_j)$ be its smoothed,
normalized map, where $\operatorname{Norm}(Z)=(Z-\min Z)/(\max Z-\min Z)$
denotes min--max normalization over map entries, with constant maps set to zero. Let $\overline a_{\mathcal U}$ be the mean of these maps
over the fixed template-token positions $\mathcal U$. We set
$A_{\sigma,r}=\operatorname{Norm}(|T_r|^{-1}\sum_{j\in T_r}
\operatorname{Norm}([\widetilde a_j-\overline a_{\mathcal U}]_+))$.
This removes shared template response; $[\cdot]_+$ denotes rectification.

\paragraph{Hidden-state complement.}
At layer $\ell$, let $v_\ell(x)$ and $h_\ell(j)$ denote the hidden states at
visual location $x$ and role token $j$, respectively. For each role $r$, we
average its token states to obtain the prototype
$\bar h_{\ell,r}=|T_r|^{-1}\sum_{j\in T_r}h_\ell(j)$. We then compute its
normalized cosine similarity to the visual state at each location $x$ as
\begin{equation}
s_{\ell,r}(x)=\operatorname{Norm}\!\left(
\cos\!\left(v_\ell(x),\bar h_{\ell,r}\right)\right).
\label{eq:hidden-similarity}
\end{equation}
We weight layers by spatial contrast
$d_{\ell,r}=\max_x s_{\ell,r}(x)-\operatorname{median}_x s_{\ell,r}(x)$, and set
$w_{\ell,r}=\operatorname{softmax}_{\ell}(\beta d_{\ell,r})$, which downweights
diffuse maps. The complement is
$S_r=\operatorname{Norm}(\sum_{\ell\in\mathcal L}w_{\ell,r}s_{\ell,r})$,
where $\mathcal L$ is the selected layer set and $\beta$ controls selectivity.
$S_r$ is neither template-subtracted nor spatially smoothed.

\paragraph{High-recall candidate acquisition.}
HSAR modulates semantic support by the attention complement:
\begin{equation}
F_r=\operatorname{Norm}\!\left(
A_{\sigma,r}+\lambda S_r\odot(1-A_{\sigma,r})
\right).
\label{eq:enhancement}
\end{equation}
The factor $(1-A_{\sigma,r})$ concentrates semantic support at weak-attention
locations; $\lambda$ sets its strength. For each role, $C_r$ contains at most
$b$ highest-mass 8-connected components of $\{x:F_r(x)\geq\alpha\}$.
Component mass is the sum of $F_r(x)$ over its grid cells. We scale grid
bounds to image coordinates and round them to pixels. We write
$C_H=\biguplus_{r\in R}C_r$. Coincident boxes retain distinct role tags. The
resulting multiset $C_H$ is passed to PSP.

\subsection{PSP: Posterior-Sufficient Pruning}
PSP takes $C_H$ as fixed. It evaluates each candidate crop in isolation and
selects the role-tagged subset used for final decoding.

\paragraph{Isolated candidate observations.}
Each $i\in C_r$ is observed once through the role-conditioned crop prompt. For
a one-role question, $M$ selects an answer or null $X$; for a multi-role
question, $Y$ indicates that role $r$ is visible in the crop. Set $p_i=1-P(X\mid i,q)$ in the
first case and $p_i=P(Y\mid i,r,q)$ otherwise. Probabilities are normalized
over the allowed response symbols at the first answer position, with
$B_i=\max\{p_i,\varepsilon\}/\max\{1-p_i,\varepsilon\}$ for the fixed
$\varepsilon=10^{-12}$. $B_i$ ranks candidate evidence rather than serving as a
calibrated object probability. Singleton roles are forced; if all roles are
singletons, PSP skips observation.

\paragraph{Finite-witness decision model.}
Let $n_r=|C_r|\geq 1$. The crops needed for role $r$ form a nonempty latent
set $W_r\subseteq C_r$. We use a parameter-free cardinality prior proportional to
$1/[k(k+1)]$, favoring smaller witness sets and assigning equal probability
to sets of the same size. Let $\mathcal O_r$ denote the isolated observations for role $r$ and
$\mathcal O=(\mathcal O_r)_{r\in R}$. The role posterior,
normalized over nonempty subsets, is
\begin{equation}
\widetilde P_r(W\mid\mathcal O_r)\ \propto\ 
\frac{\prod_{i\in W}B_i}
{|W|(|W|+1)\binom{n_r}{|W|}}.
\label{eq:posterior}
\end{equation}
For $A_r\subseteq C_r$, define witness
coverage $g_r(A_r)=\widetilde P_r(W_r\subseteq A_r\mid\mathcal O_r)$. PSP treats
observations as conditionally independent within a role and factorizes the role
posteriors. Overlapping crops can support the same evidence, so independence
is a modeling approximation. We compute $g_r$ for each prefix using elementary
symmetric polynomials. All prefixes share the same normalizer computed
over $C_r$.

\paragraph{Posterior-sufficient selection.}
\input{tables/main_results_table.tex}
Let $A=(A_r)_{r\in R}$ and let $\Omega(A)$ be the event that every role's
witness lies in its selected set. Under the factorized posterior, its joint
coverage is $G(A)=\widetilde P(\Omega(A)\mid\mathcal O)=\prod_{r\in R}g_r(A_r)$. PSP then
solves, over $A_r\subseteq C_r$,
\begin{equation}
\begin{gathered}
A^\star\in\arg\min_A\sum_{r\in R}|A_r|,\\[-1mm]
\text{s.t.}\quad
G(A)>\widetilde P\!\left(\Omega(A)^c\mid\mathcal O\right).
\end{gathered}
\label{eq:psp}
\end{equation}
PSP uses a fixed posterior-majority criterion. Ties
prefer larger $G$, then lexicographically smaller indices. Cardinality counts
role-tagged records, before the renderer merges overlapping regions.

\paragraph{Global optimization and guarantee.}
Role-wise coverage combines multiplicatively, so majority coverage for each
role need not ensure majority coverage for the question. PSP therefore
allocates crops jointly: highest-odds prefixes maximize coverage at each
size, and dynamic programming finds the smallest allocation satisfying the
joint constraint.

\smallskip
\noindent\textbf{Proposition 1 \emph{(Fixed-cardinality optimality).}}\par
\noindent For role $r$ and $k\in\{1,\ldots,n_r\}$, the $k$ largest $B_i$ maximize
$g_r(A_r)$ among all $|A_r|=k$ subsets.
\noindent\emph{Proof sketch.} In the finite posterior of
Eq.~\ref{eq:posterior}, replacing selected odds $x$ by unselected $y\geq x$
cannot decrease coverage. Repeated exchanges yield the top-$k$ prefix
$T_{r,k}$.

\smallskip
\noindent\textbf{Theorem 1 \emph{(Global minimality).}}\par
\noindent Let $D_j(K)$ be the maximum joint coverage with $K$ candidates in the
first $j$ roles. PSP computes
$D_j(K)=\max_k D_{j-1}(K-k)g_{r_j}(T_{r_j,k})$, with $D_0(0)=1$, and returns
the DP-optimal packet at the smallest $K$ whose joint coverage satisfies the
constraint in Eq.~\ref{eq:psp}. This packet has minimum cardinality under the
factorized finite-witness posterior.
\noindent\emph{Proof sketch.} Proposition~1 is optimal within each role and
size, so the recurrence maximizes $G$ for every total $K$; scanning $K$ upward
returns the first feasible size. The full packet has $G=1$ and is feasible.

Equation~\ref{eq:psp} also implies
$g_r(A_r)>\widetilde P_r(W_r\nsubseteq A_r\mid\mathcal O_r)$ for every role, so high
coverage for one role cannot compensate for insufficient coverage for another.
An incremental implementation computes coverage and joint selection in
$O(\sum_r n_r^2+|C_H|^2)$ arithmetic. RTP renders the selected crops $A^\star$
and answers from the original image and the resulting layout.
Complete proofs and edge cases are in
Appendix~\ref{sec:psp-theory}, with inference pseudocode in
Appendix~\ref{app:algorithm}.

\section{Experiments}
\subsection{Experimental Setup}
\label{sec:experiment-protocol}
\paragraph{Benchmarks and models.}
V* has 191 questions (115 attribute, 76 spatial) \citep{wu2024vstar}
and supports candidate-level grounding analysis. HR-Bench tests single- and
cross-instance perception with 200 items per resolution and one record per
correct-answer position (800 records) \citep{wang2025dcc}. We freeze Qwen2.5-VL-7B
\citep{bai2025qwen25}, Qwen3-VL-8B \citep{bai2025qwen3}, and InternVL3-8B
\citep{zhu2025internvl3}. Baselines include direct answering from the original
image, ViCrop \citep{zhang2025vicrop}, ZoomEye \citep{shen2025zoomeye},
DeepEyes \citep{zheng2025deepeyes}, DeepScan \citep{li2026deepscan}, and
HiDe \citep{liu2026hide}.

\paragraph{Implementation and metrics.}
RTP evaluations use a VRAM-expanded RTX 4080 SUPER (32 GB), greedy decoding,
and fixed model-specific localization presets. We select the shared HSAR strength
$\lambda=0.6$ once on 300 RefCOCO+ validation images \citep{yu2016refcoco},
which are disjoint from the answer benchmarks. The selection criterion balances localization accuracy, target coverage,
and candidate area before crop observation or answer decoding. The
configurations are then fixed across benchmarks.
Controlled ablations use the same role parser, prompts, renderer, greedy
decoder, and answer parser, except for the component varied in each control.
We report accuracy (\%) and compute differences in percentage points (pp)
before rounding. For each annotated V* box, we measure the fraction covered by
the crop union. We report mean coverage and the percentage of boxes at least
half covered (GT@50).
Following HiDe, Precision and area recall divide target-intersection area by the
predicted- and annotated-union areas, respectively. Context outside the
annotated boxes contributes to predicted area but not to target-intersection
area. Avg. crops counts role-tagged
components before renderer coalescing, so overlapping components can become one
rendered region.
Table~\ref{tab:evaluation-protocols} summarizes the decoder inputs for the
main evaluation and the V* diagnostics. Full configurations, prompts,
validation curves, and sensitivity analyses are provided in
Appendices~\ref{app:reproducibility}, \ref{app:validation}, and~\ref{app:sensitivity}.

\subsection{Main Results}
RTP improves over direct answering in all nine backbone--benchmark pairs in
Table~\ref{tab:main}. Against HiDe, the common crop baseline, the mean
overall gain is about 2.8 pp across the nine settings. On V*, RTP increases
accuracy from 78.5\% to 94.8\% for Qwen2.5, from 83.2\% to 95.3\% for Qwen3,
and from 80.1\% to 95.3\% for InternVL3, relative to direct answering. On
HR-Bench, the largest gains over the strongest listed FCP baselines are
5.8 pp for Qwen2.5 at 8K and 6.3 pp for InternVL3 at 4K. On Qwen2.5
HR-Bench-4K FSP, HiDe leads by 0.5 pp. In the Qwen3/V* runs in
Table~\ref{tab:main}, RTP achieves 95.3\% accuracy compared with 91.6\%
for HiDe, with nine fixes and two regressions.
Table~\ref{tab:paired-accuracy} reports paired tests and intervals for the
comparisons with HiDe and unpruned HSAR.

\subsection{Cross-Dataset Generalization}
\label{sec:fixed-preset-transfer}
We apply the existing Qwen2.5 and InternVL3 presets unchanged to ZoomBench
\citep{wei2026zooming} and TreeBench \citep{wang2026treevgr}, including layer
indices, smoothing, threshold, residual strength, and the PSP rule. We
evaluate all questions with native A--D choices: 606 of 845 on ZoomBench and
322 of 405 on TreeBench after excluding questions whose text or choices
must be read from the image.

RTP improves on HiDe in all four settings, by 2.02 pp on average.
The largest difference is +4.13 pp for Qwen2.5 on ZoomBench
(25 additional correct answers; pointwise 95\% image-cluster confidence interval
[0.84, 7.44] pp). Applying PSP to HiDe's crops also improves each point
estimate, reaching 64.4\% with InternVL3 on ZoomBench
(Table~\ref{tab:fixed-preset-transfer}).
\begin{table}[t]
\centering
\begingroup
\footnotesize
\setlength{\tabcolsep}{2pt}
\renewcommand{\arraystretch}{1.14}
\begin{tabularx}{\columnwidth}{@{}ll*{2}{>{\centering\arraybackslash}X}c*{2}{>{\centering\arraybackslash}X}@{}}
\toprule
Benchmark & Model & Base & HiDe & HiDe+PSP & RTP & $\Delta$ \\
\midrule
\multirow{2}{*}{ZoomBench}
& Qwen2.5   & 49.8 & 58.6 & \underline{59.1} & \cellcolor{rtpshade}\textbf{62.7} & +4.1 \\
& InternVL3 & 53.3 & 61.9 & \textbf{64.4} & \cellcolor{rtpshade}\underline{63.4} & +1.5 \\
\midrule
\multirow{2}{*}{TreeBench}
& Qwen2.5   & 39.1 & \underline{39.4} & \textbf{40.1} & \cellcolor{rtpshade}\textbf{40.1} & +0.6 \\
& InternVL3 & 42.5 & 42.2 & \underline{43.2} & \cellcolor{rtpshade}\textbf{44.1} & +1.9 \\
\bottomrule
\end{tabularx}
\endgroup
\caption{Answer accuracy (\%) with fixed model presets. $\Delta$ is the
RTP gain over HiDe in percentage points, computed before rounding.
Bold and underline mark the best and second-best distinct accuracies in each row.
The plug-in protocol is in Appendix~\ref{app:hide-plugin}.}
\label{tab:fixed-preset-transfer}
\end{table}

\subsection{Localization Analysis}
\label{sec:recall}
HSAR improves coverage over attention alone for every backbone and question
type (Figure~\ref{fig:motivation}a--b). When both methods keep only the
highest-mass component per role, HSAR improves GT@50 by 1.2--4.1 pp across the
three backbones. With the full candidate sets and the same PSP and decoder,
HSAR raises accuracy from 90.6\% to 95.3\% for Qwen3 and from 89.0\% to 95.3\%
for InternVL3 on all 191 V* questions.

\begin{table}[t]
\centering
\begingroup
\footnotesize
\setlength{\tabcolsep}{0.8pt}
\renewcommand{\arraystretch}{1.14}
\begin{tabularx}{\columnwidth}{>{\raggedright\arraybackslash}p{.18\columnwidth}>{\raggedright\arraybackslash}p{.12\columnwidth}*{4}{>{\centering\arraybackslash}X}}
\toprule
{\footnotesize Model} & {\footnotesize Method} & {\footnotesize\mbox{Prec.}} &
{\footnotesize\shortstack[c]{Area\\recall}} & {\footnotesize\mbox{GT@50}} &
{\footnotesize\mbox{Avg. crops}}\\
\midrule
& HiDe & \textbf{9.0} & \underline{96.0} & \underline{95.9} & \underline{2.71}\\
\rowcolor{rtpshade}\cellcolor{white} & HSAR & 7.7 & \textbf{96.2} & \textbf{96.3} & 3.16\\
\rowcolor{rtpshade}\cellcolor{white}\multirow{-3}{*}{Qwen2.5} & RTP & \underline{8.5} & 95.1 & 95.5 & \textbf{1.71}\\
\midrule
& HiDe & 4.8 & \underline{90.1} & 89.8 & \underline{3.62}\\
\rowcolor{rtpshade}\cellcolor{white} & HSAR & \underline{5.0} & \textbf{92.2} & \textbf{92.2} & 4.62\\
\rowcolor{rtpshade}\cellcolor{white}\multirow{-3}{*}{Qwen3} & RTP & \textbf{5.7} & \textbf{92.2} & \underline{91.8} & \textbf{1.59}\\
\midrule
& HiDe & \textbf{11.7} & 85.5 & 89.0 & \underline{3.84}\\
\rowcolor{rtpshade}\cellcolor{white} & HSAR & 7.8 & \textbf{93.3} & \textbf{93.9} & 9.58\\
\rowcolor{rtpshade}\cellcolor{white}\multirow{-3}{*}{InternVL3} & RTP & \underline{10.2} & \underline{92.1} & \underline{92.7} & \textbf{2.87}\\
\bottomrule
\end{tabularx}
\endgroup
\caption{Overall V* localization on 191 questions. Precision ($\uparrow$),
area recall ($\uparrow$), and GT@50 ($\uparrow$) are percentages; Avg. crops
($\downarrow$) is a count. Bold and underline mark the best and second-best
distinct values within each model--metric group. Gray rows denote stages of our
method.}
\label{tab:localization}
\end{table}

HSAR has the highest GT@50 for every backbone in
Table~\ref{tab:localization}, along with a higher average crop count. PSP removes 45.9\%, 65.6\%, and 70.0\% of the HSAR crops for
Qwen2.5, Qwen3, and InternVL3, respectively, while GT@50 changes by only $-0.8$,
$-0.4$, and $-1.2$ pp. Candidate precision also increases over HSAR for every
backbone.

\subsection{Controlled Interference and Purification}
\label{sec:psp-analysis}
To isolate interference, we hold the original image and GT-centered crops
fixed for each of the 169 V* questions with all target roles annotated. We add
$k$ random crops that overlap neither the GT crops nor each other. Qwen2.5
accuracy drops from 98.22\% at $k=0$ to 85.40\% at $k=8$ (three-seed means,
Figure~\ref{fig:motivation}c). PSP raises accuracy to 97.83\%, removing
97.58\% of the added crops and retaining 99.40\% of the GT crops. Covered area
falls from 13.56\% to 2.12\%. Appendix~\ref{sec:complete-psp-purification} gives the protocol and
aggregate results. The source package includes the per-seed CSVs.

\begin{table}[t]
\centering
\begingroup
\footnotesize
\setlength{\tabcolsep}{0.4pt}
\renewcommand{\arraystretch}{1.12}
\begin{tabularx}{\columnwidth}{@{}>{\raggedright\arraybackslash}p{.35\columnwidth}>{\raggedright\arraybackslash}p{.16\columnwidth}*{4}{>{\centering\arraybackslash}X}@{}}
\toprule
\multirow[c]{2}{*}{Source} & \multirow[c]{2}{*}{Model} & \multicolumn{2}{c}{Accuracy (\%)} & \multicolumn{2}{c}{\footnotesize Area (\%)}\\
\cmidrule(lr){3-4}\cmidrule(l){5-6}
& & Before & PSP & Before & PSP\\
\midrule
Real random & Qwen2.5 & 87.0 & \textbf{97.6} & 9.2 & \textbf{2.1}\\
Blank & Qwen2.5 & 89.7 & \textbf{95.9} & 9.2 & \textbf{2.5}\\
Patch-shuffled & Qwen2.5 & 88.8 & \textbf{97.6} & 9.2 & \textbf{2.1}\\
Layout-matched~donor & Qwen2.5 & 86.0 & \textbf{95.9} & 9.2 & \textbf{2.1}\\
\midrule
\multirow{3}{.35\columnwidth}{\raggedright Attention-only} & Qwen2.5 & 90.6 & \textbf{93.7} & 2.9 & \textbf{2.4}\\
& Qwen3 & 91.6 & \textbf{93.2} & 5.5 & \textbf{4.2}\\
& InternVL3 & 90.6 & \textbf{93.2} & 2.2 & \textbf{1.5}\\
\midrule
HiDe & Qwen2.5 & 91.1 & \textbf{93.7} & 2.8 & \textbf{2.2}\\
\bottomrule
\end{tabularx}
\endgroup
\caption{Selected PSP results on V*. The first four rows show three-seed means
for 169 questions with fixed GT crops and five $224\times224$ distractors at
matched locations. The
remaining Attention-only and HiDe rows use all 191 questions; Attention-only
uses frozen $\alpha=0.5$ maps and LPD-only decoding. Area is the percentage of
the image covered by the crop union.}
\label{tab:psp-analysis}
\end{table}

At $k=5$, we vary crop content while keeping locations and layout fixed
(Table~\ref{tab:psp-analysis}). Real crops come from the original image and
Layout-matched donor crops from other images. Blank replaces the pixels with
uniform gray, while Patch-shuffled rearranges local patches within each Real
crop.
Even Blank crops reduce accuracy to 89.7\%,
with Real and donor crops lowering it further to 87.0\% and 86.0\%,
respectively. At the same crop locations and layout, natural-image distractors
therefore cause a larger accuracy loss than blank crops.
PSP raises accuracy from 86.0\%--89.7\%
to 95.9\%--97.6\% and reduces 9.2\% covered area to 2.1\%--2.5\%. The same pattern
also appears when PSP is added to unchanged HiDe and to all three attention-only
frontends. In the separate LPD-only sweep
(Appendix~\ref{app:attention-thresholds}), Qwen3 peaks at 94.2\% with PSP
($\alpha=0.3$ and $0.4$) and 94.8\% without PSP ($\alpha=0.4$), a difference
of one correct answer.

\subsection{Ablation Studies}
We examine candidate acquisition with PSP fixed, then compare crop scoring
and selection on the same HSAR packets.

\paragraph{Candidate acquisition.}
We hold roles, PSP, rendering, and decoding fixed for Qwen2.5 on all 191 V*
questions (Table~\ref{tab:hsar-ablation}). Hidden-state similarity alone
yields 124.78 crops per question. Adding the hidden-state map directly to
attention raises GT@50 from 91.4\% to 94.3\%. Gating the added term by
$1-A_{\sigma,r}$ reduces its contribution where attention is already high and
raises GT@50 to 96.3\%. Compared with attention alone, full HSAR improves
GT@50 by 4.9 pp and answer accuracy by 3.7 pp with 1.40 additional crops per
question.

\begin{table}[t]
\centering
\begingroup
\footnotesize
\setlength{\tabcolsep}{0.55pt}
\renewcommand{\arraystretch}{1.16}
\begin{tabularx}{\columnwidth}{>{\raggedright\arraybackslash}p{.27\columnwidth}*{5}{>{\centering\arraybackslash}X}}
\toprule
{\footnotesize\shortstack[c]{HSAR\\variant}} & {\footnotesize\shortstack[c]{Answer\\acc.}} & {\footnotesize\shortstack[c]{GT@\\50}} & {\footnotesize\shortstack[c]{Mean\\cov.}} & {\footnotesize\shortstack[c]{Avg.\\crops}} & {\footnotesize\shortstack[c]{Covered\\area}}\\
\midrule
Attention only     & \textit{91.1} & \textit{91.4} & \textit{90.1} & \textbf{1.76} & \textbf{1.2}\\
Hidden state only  & 86.9 & 88.6 & 86.1 & 124.78 & 32.5\\
Direct addition    & \underline{94.2} & \underline{94.3} & \underline{92.3} & \underline{2.29} & \underline{1.7}\\
\rowcolor{rtpshade}
\textbf{Full HSAR} & \textbf{94.8} & \textbf{96.3} & \textbf{95.6} & \textit{3.16} & \textit{3.0}\\
\bottomrule
\end{tabularx}
\endgroup
\caption{HSAR internal ablation on Qwen2.5-VL and all 191 V* questions.
Answer accuracy, GT@50, mean coverage, and area are percentages. Accuracy
uses the same PSP across rows. Avg. crops is the first-stage packet size.
Bold, underline, and italics mark
the first, second, and third result, respectively, for each metric.}
\label{tab:hsar-ablation}
\end{table}

\paragraph{Crop scoring.}
With one crop retained per role from the same HSAR candidates, isolated-crop
odds outperform component mass in six of seven settings (mean gain 2.82 pp).
On InternVL3/V*, accuracy rises from 86.4\% to 95.3\%.
A two-rater audit on InternVL3/V* assesses local answerability for attributes
and role visibility for relations. Blinded to the ranking method, the raters
judge crops from the union of both selections. Selected-crop validity rises
from 76.83\% to 93.59\%, a gain of 16.75 pp (95\% paired image-cluster
interval [11.78, 21.99] pp), with inter-rater agreement $\kappa=0.899$.
In a separate InternVL3/V* run, we shuffle scores within each role while
keeping the number of selected crops per role fixed. Full PSP accuracy with
the original scores is 8.73 pp higher than the average over three shuffles
(95\% image-cluster interval [5.58, 12.22] pp;
Appendix~\ref{app:score-selector-controls}).

\paragraph{Evidence selection.}
On the same HSAR packets, PSP improves accuracy in 11 of 13 original and
transfer settings, with one tie and one decrease. The mean gain is 1.84 pp,
with 60.45\% fewer role-tagged candidates. On V*, InternVL3 spatial accuracy
rises from 86.8\% to 97.4\%, with 70.0\% fewer first-stage crops overall.
On InternVL3/HR-Bench-4K, the gain is 5.25 pp (95\% image-cluster interval
[1.92, 8.88] pp; Holm-adjusted $p=0.0352$); the gain at 8K is also 5.25 pp.
These larger gains coincide with InternVL3's larger Stage-I packets.
Table~\ref{tab:stage-ablation} gives the V* results.

\paragraph{Joint selection.}
In the same 4K stage run, joint selection achieves 80.9\% accuracy (647/800),
versus 80.4\% (643/800) for independent role selection.
Both selectors agree on the 772 records whose independent packets satisfy
joint coverage. On the other 28 records (seven questions with permuted
choices), accuracy rises from 39.3\% to 53.6\%, with four fixes and no
regressions.
On InternVL3, replacing the size prior or applying rank-preserving odds power
transforms changes accuracy by less than 1 pp from the default on each of
V*, TreeBench, and ZoomBench. Full stage, selector, and sensitivity results
are in Appendix~\ref{sec:supp-ablations}.

\begin{table}[t]
\centering
\begingroup
\footnotesize
\setlength{\tabcolsep}{1.20pt}
\renewcommand{\arraystretch}{1.12}
\begin{tabularx}{\columnwidth}{>{\raggedright\arraybackslash}p{.18\columnwidth}>{\raggedright\arraybackslash}p{.13\columnwidth}*{4}{>{\centering\arraybackslash}X}}
\toprule
\multirow[c]{2}{*}{Model} & \multirow[c]{2}{*}{Stage} & \multicolumn{3}{c}{Answer acc. (\%)} &
\multirow[c]{2}{*}{{\footnotesize\shortstack[c]{Avg.\\crops}}}\\
\cmidrule(lr){3-5}
& & Attr. & Spatial & Overall & \\
\midrule
& HSAR & 97.4 & 85.5 & 92.7 & 3.16\\
\rowcolor{rtpshade}\cellcolor{white} & RTP & \textbf{98.3} & \textbf{89.5} & \textbf{94.8} & \textbf{1.71}\\
\rowcolor{rtpshade}\cellcolor{white}\multirow{-3}{*}{Qwen2.5} & $\Delta$ & +0.9 & +3.9 & +2.1 & $-$45.9\%\\
\midrule
& HSAR & 95.7 & 89.5 & 93.2 & 4.62\\
\rowcolor{rtpshade}\cellcolor{white} & RTP & \textbf{96.5} & \textbf{93.4} & \textbf{95.3} & \textbf{1.59}\\
\rowcolor{rtpshade}\cellcolor{white}\multirow{-3}{*}{Qwen3} & $\Delta$ & +0.9 & +3.9 & +2.1 & $-$65.6\%\\
\midrule
& HSAR & 93.9 & 86.8 & 91.1 & 9.58\\
\rowcolor{rtpshade}\cellcolor{white} & RTP & \textbf{93.9} & \textbf{97.4} & \textbf{95.3} & \textbf{2.87}\\
\rowcolor{rtpshade}\cellcolor{white}\multirow{-3}{*}{InternVL3} & $\Delta$ & +0.0 & +10.5 & +4.2 & $-$70.0\%\\
\bottomrule
\end{tabularx}
\endgroup
\caption{Module-level ablation on all 191 V* questions. HSAR uses all first-stage
crops and RTP applies PSP. $\Delta$ gives accuracy changes in pp and relative
changes in crop count in \%, computed before rounding.}
\label{tab:stage-ablation}
\end{table}

\subsection{Efficiency and Scope}
\paragraph{Efficiency.}
In a separate Qwen2.5 V* timing run on one RTX 4080 SUPER, RTP achieves
93.7\% accuracy in 954.0 s, compared with 91.6\% in 854.1 s for
HiDe. This adds four correct answers and 11.7\% more time. Peak allocation
is 18.95 GiB for RTP and 19.26 GiB for HiDe. Computing role coverage curves
and selecting the joint packet takes 0.25 ms per question on average
(0.012\% of the PSP time including final decoding). Most of the additional
work comes from observing candidates. See Appendix~\ref{app:efficiency} for
the timing protocol and the crop-count profile.

\paragraph{Scope.}
RTP requires white-box access and uses multiple-choice decoding. Our
guarantee concerns minimum cardinality under the finite-witness posterior,
not score calibration or answer correctness. PSP selects
from the HSAR candidates at crop resolution: a retained crop can lose fine
detail or include a distractor even when it covers the target box.
Figure~\ref{fig:additional_hsar} shows additional examples.
Appendix~\ref{app:limitations} gives failure analyses and discusses
patch-level extensions.

\section{Conclusion}
RTP separates region discovery from the selection of crops used for answering.
HSAR recovers candidate regions missed by attention, and PSP uses isolated
observations to find the smallest role-tagged packet satisfying joint coverage
under the finite-witness posterior. On V*, pruning the HSAR crops with PSP
improves accuracy by 2.1--4.2 pp across the three backbones. With the target
crops held fixed, PSP recovers most of the accuracy lost to distractors. The
Qwen2.5 and InternVL3 presets transfer to ZoomBench and TreeBench, and PSP
also improves accuracy with HiDe's original crops.

%% file: tables/main_results_table.tex
\begin{table*}[t]
\centering
\begingroup
\footnotesize
\setlength{\tabcolsep}{2.35pt}
\renewcommand{\arraystretch}{1.14}
\begin{tabularx}{\textwidth}{ll*{9}{>{\centering\arraybackslash}X}}
\toprule
\multicolumn{1}{l}{\multirow[c]{2}{*}{Model}} & \multirow[c]{2}{*}{Method} & \multicolumn{3}{c}{V*} & \multicolumn{3}{c}{HR-Bench-4K} & \multicolumn{3}{c}{HR-Bench-8K}\\
\cmidrule(lr){3-5}\cmidrule(lr){6-8}\cmidrule(lr){9-11}
& & Attr. & Spat. & Overall & FSP & FCP & Overall & FSP & FCP & Overall\\
\midrule
\multirow{6}{*}{Qwen2.5-VL-7B}
& Base & 82.6 & 72.4 & 78.5 & 89.5 & 54.5 & 72.0 & 83.8 & 51.3 & 67.5\\
& ViCrop (ICLR'25) & 89.6 & 71.1 & 82.2 & 90.5 & 57.5 & 74.0 & 85.5 & 53.0 & 69.3\\
& DeepEyes (ICLR'26)\textsuperscript{\textdagger} & 91.3 & \underline{88.2} & 90.1 & 91.3 & 59.0 & 75.1 & 86.8 & \underline{58.5} & 72.6\\
& DeepScan (CVPR'26) & 93.0 & 86.8 & 90.6 & 90.1 & \underline{59.7} & 75.0 & 87.2 & 57.6 & 72.4\\
& HiDe (ICML'26) & \underline{94.8} & \underline{88.2} & \underline{92.1} & \textbf{95.5} & 59.5 & \underline{77.5} & \underline{93.5} & 57.3 & \underline{75.4}\\
\rowcolor{rtpshade}\cellcolor{white} & \textbf{RTP (Ours)} & \textbf{98.3} & \textbf{89.5} & \textbf{94.8} & \underline{95.0} & \textbf{64.0} & \textbf{79.5} & \textbf{94.8} & \textbf{64.3} & \textbf{79.5}\\
\midrule
\multirow[c]{5}{*}{Qwen3-VL-8B}
& Base & 85.2 & 80.3 & 83.2 & 90.8 & 63.5 & 77.1 & 84.5 & 60.8 & 72.6\\
& ViCrop (ICLR'25) & 86.1 & 82.9 & 84.8 & 93.0 & 64.0 & 78.5 & 86.5 & 61.5 & 74.0\\
& ZoomEye (EMNLP'25) & \underline{92.2} & 86.8 & 90.1 & 92.5 & 65.0 & 78.8 & 88.5 & 62.5 & 75.5\\
& HiDe (ICML'26) & \underline{92.2} & \underline{90.8} & \underline{91.6} & \underline{93.8} & \underline{69.5} & \underline{81.6} & \underline{93.5} & \underline{67.3} & \underline{80.4}\\
\rowcolor{rtpshade}\cellcolor{white} & \textbf{RTP (Ours)} & \textbf{96.5} & \textbf{93.4} & \textbf{95.3} & \textbf{94.8} & \textbf{70.8} & \textbf{82.8} & \textbf{95.3} & \textbf{67.8} & \textbf{81.5}\\
\midrule
\multirow{4}{*}{InternVL3-8B}
& Base & 81.7 & 77.6 & 80.1 & 83.3 & 58.0 & 70.6 & 79.3 & 59.3 & 69.3\\
& ViCrop (ICLR'25) & 88.7 & 75.0 & 83.3 & 88.0 & 57.0 & 72.5 & 82.8 & 54.8 & 68.8\\
& HiDe (ICML'26) & \underline{92.2} & \underline{90.8} & \underline{91.6} & \underline{90.0} & \underline{63.5} & \underline{76.8} & \underline{92.2} & \underline{62.0} & \underline{77.1}\\
\rowcolor{rtpshade}\cellcolor{white} & \textbf{RTP (Ours)} & \textbf{93.9} & \textbf{97.4} & \textbf{95.3} & \textbf{92.0} & \textbf{69.8} & \textbf{80.9} & \textbf{94.8} & \textbf{65.5} & \textbf{80.1}\\
\bottomrule
\end{tabularx}
\endgroup
\caption{Answer accuracy (\%) on fine-grained high-resolution benchmarks.
Bold and underline mark the best and
second-best result within a backbone--metric column. \textsuperscript{\textdagger} denotes
a method trained with reinforcement learning.}
\label{tab:main}
\end{table*}

%% file: metadata/acknowledgments.tex
\section*{Acknowledgments}
This work was supported by the Science and Technology Program of Xinjiang
Uyghur Autonomous Region (2025LQ02004).

%% file: appendices/technical_appendix.tex
\section{Reproducibility Details}
\label{app:reproducibility}
V*, HR-Bench-4K, and HR-Bench-8K share the same inference procedure. The
dataset adapters provide the image, question, and choices.

\subsection{Evaluation Protocol}
Role extraction uses the question stem alone. The final decoder receives the
answer choices, as does the isolated crop prompt for unary roles. PSP scores
each crop before decoding the selected packet. Within each controlled ablation,
we use identical coordinate rounding, rendering, answer prompts, decoding,
and parsing. The attention--HSAR comparison tests candidate acquisition;
HSAR--PSP tests selection from a fixed candidate set; crop injection tests
the effect of additional regions. Table~\ref{tab:evaluation-protocols}
specifies the question sets and decoder inputs.

\begin{table}[H]
\centering
\footnotesize
\begin{tabularx}{\columnwidth}{@{}>{\raggedright\arraybackslash}p{.29\columnwidth}>{\raggedright\arraybackslash}p{.24\columnwidth}>{\raggedright\arraybackslash}X@{}}
\toprule
Evaluation & Questions & Answer input \\
\midrule
Direct baseline & Main and transfer sets & Original image \\
RTP & Same sets & Original image and crop LPD \\
Attention sweep & V*, 191 & Crop LPD \\
Crop injection & V*, strict 169 & Original image and compact LPD of GT and injected crops \\
\bottomrule
\end{tabularx}
\caption{Decoder inputs for the main evaluations and the two V* diagnostics.
LPD is the layout-preserving crop rendering.}
\label{tab:evaluation-protocols}
\end{table}

\subsection{Frozen Configurations}
All answer-generating models are frozen, white-box checkpoints: inference has
access to the attention and hidden-state representations used by RTP, but no
model parameter is updated. The Qwen2.5-VL-7B adapter uses attention layer 15,
hidden layers 7/15/23, attention smoothing
$\sigma=3$, and $\alpha=0.7$. The Qwen3-VL-8B adapter uses attention layer
19, hidden layers 9/19/29, $\sigma=3$, and $\alpha=0.7$. The InternVL3-8B
adapter uses attention layer 17, hidden layers 7/15/23, $\sigma=2$,
and $\alpha=0.6$. It uses up to 36 local tiles per image and adds a
thumbnail for images split into multiple tiles. Hidden-state semantic maps are
unsmoothed; spatial-contrast layer weights use the fixed softmax inverse
temperature $\beta=4$. The residual-fusion strength is $\lambda=0.6$ for every
backbone and benchmark, selected once using the validation protocol below.
PSP clips evidence odds with $\varepsilon=10^{-12}$.
In the main RTP evaluations, we rank 8-connected components by map mass,
retain up to 100 per role, and count role-tagged candidates before the
renderer merges overlapping regions. For Qwen2.5-VL timing and controlled
experiments, we use greedy decoding and limit the processor's image area
to $16384\times28^2$ pixels.

\subsection{Decoding and Aggregation}
Each fixed benchmark and ablation configuration uses one greedy run.
Crop injection draws three independent streams (seeds 20260707, 20260717,
and 20260727). The $k$-crop packet is a prefix of the $(k+1)$-crop packet
within each stream. The before/after-PSP comparisons reuse crop locations and
order. We report means and sample standard deviations across streams, with
descriptive paired $t$ intervals for the semantic controls. Crop counts are
averaged per question unless otherwise noted.

\subsection{Prompts and Answer Decoding}
\label{app:role-search-prompts}
The role extractor returns answer-bearing visual referents, removes the unknown
attribute, preserves instance-identifying modifiers, and separates distinct
participants. Appendix~\ref{app:complete-locator-prompt} shows example outputs.
The source package contains the full prompt. For each returned role,
HSAR uses the template
\begin{quote}\small\ttfamily
Search the following entity in the image: \{role\}
\end{quote}
\Needspace{10\baselineskip}
For a multi-role question, the isolated-crop PSP prompt is
\begin{quote}\small\ttfamily
The supplied image is one candidate crop.\\
Target visual role: \{role\}\\
Return Y only if the target visual role is visibly present in this crop.
Otherwise return N.\\
Answer with exactly one symbol: Y or N.
\end{quote}
\Needspace{14\baselineskip}
For a one-role question, it is
\begin{quote}\small\ttfamily
The supplied image is one candidate crop for a target visual role.\\
Target visual role: \{role\}\\
\{question\}\\
Return X if the crop does not visibly contain the target role or does not
provide enough visual evidence for the question. Otherwise return the answer
option letter.\\
Answer with exactly one symbol from: A, \ldots, X.
\end{quote}
Here the ellipsis denotes the ordered answer-option symbols followed by the
null symbol X; it is not literal prompt text. Final answering receives the
unchanged benchmark question and choices together with the layout-preserving
rendered packet, and produces one symbol by greedy decoding. The prompts are
role-conditioned: multi-role observations test visibility of the specified
role, while unary observations also test whether the crop alone supports
the requested answer.

\paragraph{Observation probabilities.}
We use the next-token logits at the final input position, before generating
an answer. For each allowed symbol $s$, let $V_s$ be the distinct token IDs
that encode $s$ or a space followed by $s$ as a single token. Multi-token
encodings are omitted; a symbol without a single-token encoding raises an
error. With logits $z_t$, we compute
$\ell_s=\log\sum_{t\in V_s}\exp z_t$ and
$P(s)=\exp\ell_s/\sum_{u\in\mathcal S}\exp\ell_u$.
The allowed set $\mathcal S$ is $\{Y,N\}$ for multi-role observations and
the question's option letters plus $X$ for unary observations. Logits are
converted to float32 before this calculation. For numerical stability, we apply
a lower bound of $\varepsilon=10^{-12}$ to the denominator and then to the
resulting odds. The selector rejects non-finite values.

\input{appendices/complete_locator_prompt}

\subsection{Role-Extraction Reliability}
We assess role extraction on 191 V* questions and 200 distinct HR-Bench-4K
question stems. For this audit, Qwen2.5-VL-7B extracts roles from each
stem without access to the answer choices. An output
passes the format check if it contains exactly one
\texttt{<FINAL\_OUTPUT>...</FINAL\_OUTPUT>} line with a nonempty role list and
no generic standalone role. On failure, Qwen3-VL-8B reviews the question stem,
raw response, and parsed roles, and the extractor runs a second time.

\begin{table}[H]
\centering
\begingroup
\scriptsize
\setlength{\tabcolsep}{1.1pt}
\renewcommand{\arraystretch}{1.20}
\begin{tabularx}{0.99\columnwidth}{@{}>{\raggedright\arraybackslash}p{1.70cm} >{\centering\arraybackslash}p{0.60cm} *{5}{>{\centering\arraybackslash}X}@{}}
\toprule
Dataset & Units & \shortstack[c]{First\\pass\\strict} & \shortstack[c]{Repair\\strict} & \shortstack[c]{Final\\strict} & \shortstack[c]{Final\\usable\\roles} & \shortstack[c]{Sem.\\audit}\\
\midrule
V* & 191 & 183/191 & 7/8 & 190/191 & 191/191 & 191/191\\
HR-Bench-4K & 200 & 197/200 & 3/3 & 200/200 & 200/200 & 199/200\\
\bottomrule
\end{tabularx}
\endgroup
\caption{Role extraction on V* and HR-Bench-4K. Each HR-Bench question appears
in four option orders, with the correct answer in each position once.
\emph{Usable roles}
counts cases where the parser recovers a nonempty list. The manual audit
checks whether the phrases identify the localization targets, such as an
object part, a text-bearing region, or both entities in a relation.}
\label{tab:role-extraction-audit}
\end{table}

The parser recovers a nonempty role list for all 391 questions
(Table~\ref{tab:role-extraction-audit}). Manual inspection confirms that the
roles identify the intended visual targets in 390 cases (99.7\%).
Three runs with greedy decoding produce identical role lists.

\section{RTP Algorithm}
\label{app:algorithm}
Algorithm~\ref{alg:rtp} gives the inference procedure. The prompts are in
Appendix~\ref{app:reproducibility} and the dynamic program is derived in
Appendix~\ref{sec:psp-theory}.

\begin{algorithm}[t]
\caption{RTP: Recall Then Prune}
\label{alg:rtp}
\small
\begin{algorithmic}[1]
\Require image $I$, question $q$, frozen white-box MLLM $M$;
HSAR parameters $(\alpha,b,\lambda)$
\Ensure selected role-tagged packet $A^\star$ and answer $\hat y$
\Statex \textcolor{capacityblue}{\rule{\linewidth}{0.35pt}}
\Statex \textcolor{capacityblue}{\textbf{Stage I --- HSAR: recall-oriented candidate acquisition}}
\State $\mathcal R\gets\textsc{ParseRoles}(q)$
\ForAll{$r\in\mathcal R$}
  \State $(A_{\sigma,r},\{h_{\ell,r}\})\gets\textsc{WhiteBoxForward}(M,I,r)$
  \State $S_r\gets\textsc{ComposeSemanticMap}(\{h_{\ell,r}\},r)$
  \State $F_r\gets\operatorname{Norm}(A_{\sigma,r}+\lambda S_r\odot(1-A_{\sigma,r}))$
  \State $C_r\gets\textsc{TopComponents}(F_r,\alpha,b)$
\EndFor
\State $C_H\gets\biguplus_{r\in\mathcal R}C_r$ \Comment{role-tagged candidates}
\State $n_r\gets|C_r|$ for each $r\in\mathcal R$
\Statex \textcolor{capacityblue}{\rule{\linewidth}{0.35pt}}
\Statex \textcolor{capacityblue}{\textbf{Stage II --- PSP: posterior-sufficient pruning}}
\If{$|C_r|=1$ for every $r\in\mathcal R$}
  \State $A^\star\gets C_H$
\Else
  \ForAll{$r\in\mathcal R$ and $i\in C_r$}
    \State $o_{ir}\gets\textsc{IsolatedObserve}(M,i,r,q)$
    \State $B_{ir}\gets\textsc{EvidenceOdds}(o_{ir})$
  \EndFor
  \ForAll{$r\in\mathcal R$}
    \State $T_{r,k}\gets\textsc{TopKByOdds}(C_r,\{B_{ir}\})$, for $k=1,\ldots,|C_r|$
    \State $\displaystyle g_r(k)\gets
      \frac{\sum_{j=1}^{k}a_{r,j}e_j(B_{T_{r,k}})}
      {\sum_{j=1}^{n_r}a_{r,j}e_j(B_{C_r})}$ \Comment{fixed complete-domain normalizer}
  \EndFor
  \State $A^\star\gets\textsc{MinCardinalityDP}(\{g_r(k)\}_{r,k})$
\EndIf
\State $\hat y\gets\textsc{Answer}(M,\textsc{Render}(I,A^\star),q)$
\State \Return $A^\star,\hat y$
\end{algorithmic}
\end{algorithm}

In Algorithm~\ref{alg:rtp}, \textsc{WhiteBoxForward} uses the search
prompt in Appendix~\ref{app:role-search-prompts} for each role $r$. We set
$a_{r,j}=[Z_{n_r}j(j+1)\binom{n_r}{j}]^{-1}$, where
$Z_{n_r}=n_r/(n_r+1)$; Appendix~\ref{sec:psp-theory} derives the prior.
The coverage denominator is evaluated once on the full domain $C_r$.
Every role had at least one candidate in the reported runs.
\textsc{EvidenceOdds} rejects non-finite values and floors nonnegative odds at
a positive constant.

\section{Ablations}
\label{sec:supp-ablations}
\begin{figure*}[t]
\centering
\includegraphics[width=.98\textwidth]{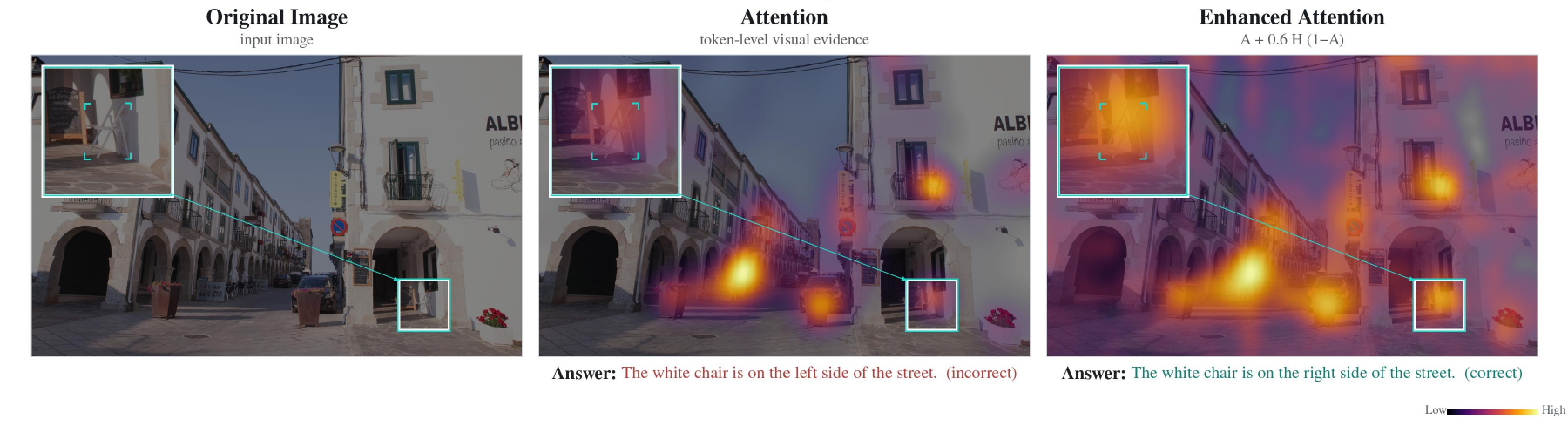}\\
\includegraphics[width=.98\textwidth]{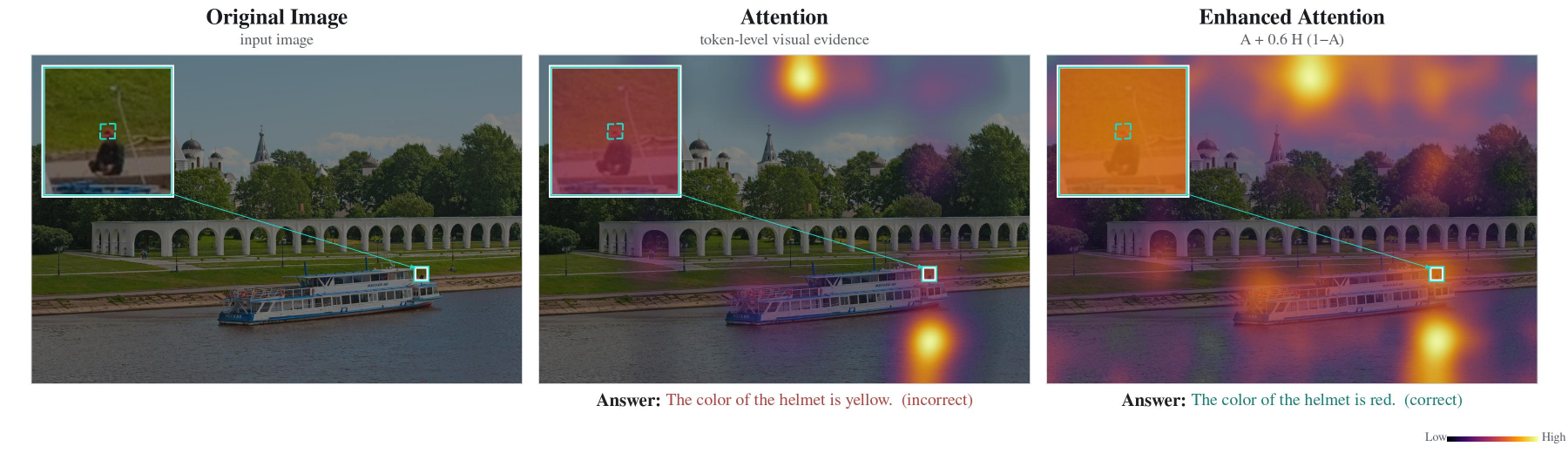}
\caption{Additional HSAR recovery cases on V*. In the Qwen2.5-VL white-chair
case (top) and Qwen3-VL helmet case (bottom), attention-only localization
under-covers the target. The fused HSAR map covers the target and changes the
downstream prediction to the correct answer.}
\label{fig:additional_hsar}
\end{figure*}

Table~\ref{tab:hsar-ablation} isolates the contributions of the HSAR
components. Here we examine how PSP uses the resulting candidates.
Figure~\ref{fig:additional_hsar} shows two regions recovered by HSAR.

\subsection{Stage Interaction}
Across the 13 settings in Table~\ref{tab:module-ablation-supp}, PSP reduces
the number of HSAR crops by 60.45\% on average and improves accuracy by
1.84 pp. InternVL3 shows the largest gains. At both HR-Bench resolutions,
PSP removes over 70\% of the candidates and raises accuracy by 5.25 pp.

\begin{table*}[t]
\centering
\begingroup
\scriptsize
\setlength{\tabcolsep}{0.25pt}
\renewcommand{\arraystretch}{1.28}
\begin{tabularx}{\textwidth}{@{}>{\centering\arraybackslash}p{.090\textwidth}>{\centering\arraybackslash}p{.060\textwidth}*{12}{>{\centering\arraybackslash}X}@{}}
\toprule
Model & Stage & \multicolumn{3}{c}{V* acc. (\%)} &
\multirow{2}{*}{\shortstack{V* Avg.\\crops $\downarrow$}} &
\multicolumn{3}{c}{HR-Bench-4K acc. (\%)} &
\multirow{2}{*}{\shortstack{HR-Bench\\4K Avg.\\crops $\downarrow$}} &
\multicolumn{3}{c}{HR-Bench-8K acc. (\%)} &
\multirow{2}{*}{\shortstack{HR-Bench\\8K Avg.\\crops $\downarrow$}}\\
\cmidrule(lr){3-5}\cmidrule(lr){7-9}\cmidrule(lr){11-13}
& & Attr. & Spatial & Overall & & FSP & FCP & Overall & & FSP & FCP & Overall & \\
\midrule
& HSAR & 97.39 & 85.53 & 92.67 & 3.16 & 95.00 & 64.00 & 79.50 & 5.43 & 94.00 & 64.25 & 79.13 & 5.18\\
\rowcolor{rtpshade}\cellcolor{white} & RTP & \textbf{98.26} & \textbf{89.47} & \textbf{94.76} & \textbf{1.71} & \textbf{95.00} & \textbf{64.00} & \textbf{79.50} & \textbf{2.43} & \textbf{94.75} & \textbf{64.25} & \textbf{79.50} & \textbf{2.49}\\
\rowcolor{rtpshade}\cellcolor{white}\multirow{-3}{*}{Qwen2.5} & $\Delta$ & +0.87 & +3.95 & +2.09 & $-$45.9\% & +0.00 & +0.00 & +0.00 & $-$55.1\% & +0.75 & +0.00 & +0.38 & $-$51.8\%\\
\midrule
& HSAR & 95.65 & 89.47 & 93.19 & 4.62 & 93.50 & 70.75 & 82.13 & 7.33 & 93.75 & \textbf{69.00} & 81.38 & 6.80\\
\rowcolor{rtpshade}\cellcolor{white} & RTP & \textbf{96.52} & \textbf{93.42} & \textbf{95.29} & \textbf{1.59} & \textbf{94.75} & \textbf{70.75} & \textbf{82.75} & \textbf{1.64} & \textbf{95.25} & 67.75 & \textbf{81.50} & \textbf{1.71}\\
\rowcolor{rtpshade}\cellcolor{white}\multirow{-3}{*}{Qwen3} & $\Delta$ & +0.87 & +3.95 & +2.09 & $-$65.6\% & +1.25 & +0.00 & +0.63 & $-$77.7\% & +1.50 & $-$1.25 & +0.13 & $-$74.8\%\\
\midrule
& HSAR & 93.91 & 86.84 & 91.10 & 9.58 & 89.25 & 62.00 & 75.63 & 14.46 & 89.75 & 60.00 & 74.88 & 11.86\\
\rowcolor{rtpshade}\cellcolor{white} & RTP & \textbf{93.91} & \textbf{97.37} & \textbf{95.29} & \textbf{2.87} & \textbf{92.00} & \textbf{69.75} & \textbf{80.88} & \textbf{4.15} & \textbf{94.75} & \textbf{65.50} & \textbf{80.13} & \textbf{3.31}\\
\rowcolor{rtpshade}\cellcolor{white}\multirow{-3}{*}{InternVL3} & $\Delta$ & +0.00 & +10.53 & +4.19 & $-$70.0\% & +2.75 & +7.75 & +5.25 & $-$71.3\% & +5.00 & +5.50 & +5.25 & $-$72.1\%\\
\bottomrule
\end{tabularx}
\endgroup
\par\smallskip
\begingroup
\footnotesize
\setlength{\tabcolsep}{2pt}
\renewcommand{\arraystretch}{1.14}
\begin{tabular*}{\textwidth}{@{\extracolsep{\fill}}llcccccc@{}}
\toprule
Benchmark & Model & Correct (HSAR $\to$ RTP) & HSAR (\%) & RTP (\%) &
$\Delta$ (pp) & Avg. crops (HSAR $\to$ RTP) & $\Delta$ crops (\%)\\
\midrule
\multirow{2}{*}{ZoomBench}
& Qwen2.5 & $367\to380$ & 60.56 & \textbf{62.71} & $+2.15$ & $4.12\to2.35$ & $-42.91$\\
& InternVL3 & $377\to384$ & 62.21 & \textbf{63.37} & $+1.16$ & $12.41\to6.33$ & $-48.99$\\
\midrule
\multirow{2}{*}{TreeBench}
& Qwen2.5 & $130\to129$ & \textbf{40.37} & 40.06 & $-0.31$ & $6.67\to3.88$ & $-41.88$\\
& InternVL3 & $139\to142$ & 43.17 & \textbf{44.10} & $+0.93$ & $23.29\to7.49$ & $-67.82$\\
\bottomrule
\end{tabular*}
\endgroup
\caption{Decoding with all HSAR crops or the subset selected by PSP on V*
(191 questions), HR-Bench-4K/8K (800 records each), ZoomBench (606 questions),
and TreeBench (322 questions). FSP and FCP denote single-instance and
cross-instance perception. We compute accuracy differences (pp) and relative
changes in crop count (\%) before rounding and give each setting equal
weight in the averages.}
\label{tab:module-ablation-supp}
\end{table*}
 
\subsection{Isolated-Crop Scoring}
\label{app:score-selector-controls}
PSP builds its finite-witness posterior from isolated-crop odds $B_i$.
We test whether these scores identify useful visual evidence through matched
rankings, blinded human judgments, and within-role score permutations.
For the rankings in Table~\ref{tab:score-audit}, we retain one candidate per
role and share the HSAR candidates, renderer, and decoder. Mass sums the
fused-map values within each candidate component, while Odds uses $B_i$
from the isolated observation.
Odds improves answering in six of seven settings, by 2.82 pp on average.
On InternVL3/V*, it recovers 18 answers and loses one relative to Mass,
raising the correct-answer count from 165 to 182.

\begin{table}[t]
\centering
\footnotesize
\setlength{\tabcolsep}{3pt}
\begin{tabular}{llrrr}
\toprule
Data & Backbone & $n$ & Mass & Odds \\
\midrule
V* & Qwen2.5 & 191 & 178 & 183 \\
V* & Qwen3 & 191 & 179 & 181 \\
V* & InternVL3 & 191 & 165 & 182 \\
Zoom & Qwen2.5 & 606 & 358 & 379 \\
Zoom & InternVL3 & 606 & 373 & 390 \\
Tree & Qwen2.5 & 322 & 130 & 129 \\
Tree & InternVL3 & 322 & 140 & 144 \\
\bottomrule
\end{tabular}
\caption{Correct answers when selecting one crop per role from the same HSAR
packet by component mass or isolated-crop odds. Zoom and Tree denote the
matched subsets in Table~\ref{tab:fixed-preset-transfer}.}
\label{tab:score-audit}
\end{table}

To assess the evidence identified by each ranking, two raters independently
evaluated the union of crops selected by component mass and isolated-crop
odds on InternVL3/V*. The audit covers 343 annotation items across 267
paired roles in 191 questions. Raters saw the crop and the task. The
interface hid the ranking method, scores, and model predictions.

For attribute questions, a valid crop must show the target and provide
enough evidence to answer the question. For spatial questions, the
specified role must be visible. We count only affirmative judgments as
valid and average across roles within each question, then across questions
and raters. Ranking by isolated-crop odds raises selected-crop validity
from 76.83\% to 93.59\%, a paired gain of 16.75 pp
(95\% image-cluster interval [11.78, 21.99] pp).
The raters agree on 96.21\% of three-way labels
(\(\kappa=0.899\)).

\paragraph{Score--crop correspondence.}
In a separate InternVL3 run on V*, we shuffle scores among crops within
each role, preserving the score distribution and the number of crops selected per
role. We render and decode each new selection.

Full PSP answers 181 of 191 questions correctly with the original scores
and 160, 165, and 168 after shuffling (seeds 39328, 20261030, and 20261031).
Averaging the three permutations within each image gives an 8.73 pp gain
for the original scores (95\% image-cluster CI [5.58, 12.22] pp).
For \mbox{Top-1}, the gain is 11.69 pp (182 correct vs.\ 158, 159, and 162).

On the 169 questions with all target roles annotated, Full PSP achieves 92.38\% GT@50
(206 of 223 target boxes), 41.26 pp above the shuffled average of
51.12\% (114 boxes).

\subsection{Adaptive Joint Evidence Selection}
\label{app:joint-selection}
PSP ranks crops within each role by their isolated scores, then finds
the smallest set that meets the joint coverage criterion.

\paragraph{Adaptive crop counts and selection cost.}
On V*, the number of crops retained by PSP ranges from 1 to 12 for
Qwen2.5, 1 to 5 for Qwen3, and 1 to 27 for InternVL3. On HR-Bench-4K,
InternVL3 retains 1 to 47 crops under the same coverage criterion.
The ranges and means for each setting are in
\texttt{data/psp\_adaptive\_packet\_summary.csv}.

Given the scores, PSP computes the coverage curves and allocates crops
across roles without further model calls. On Qwen2.5/V*, this takes
0.25 ms per question, or 0.012\% of the total PSP time including final
decoding (Appendix~\ref{app:efficiency}).

\paragraph{Selection with shared evidence scores.}
Top-1 and Top-2 keep up to one or two crops per role. The threshold rule
keeps crops with $B_i\geq1$, falling back to the top crop for an empty role.
PSP chooses the smallest joint allocation satisfying the coverage
constraint. These rules use the same candidates, odds, renderer, and decoder.
We aggregate equally over 28 official category-by-backbone groups: V*
attribute/spatial, HR-Bench Single/Cross for InternVL3 at both resolutions,
and TreeBench's nine categories for each tested backbone. ZoomBench has no
per-question official category labels in the evaluated release.

\Needspace{10\baselineskip}
Full PSP ranks first among these four rules in both category-balanced
accuracy (64.39\%) and mean rank (1.79), and places in the top two in 22 of
the 28 groups, including ties. Top-1, Top-2, and thresholding obtain
64.04\%, 62.38\%, and 63.96\%, with mean ranks 1.89, 2.89, and 1.96,
respectively. A rule's rank within a group is one plus the number of rules with
strictly higher accuracy. The counts for each group are in
\texttt{data/psp\_official\_category\_counts.csv}.

In this comparison on InternVL3/HR-Bench-4K, Full PSP makes 643 correct
predictions across 800 records, compared with 635 for Top-2, and uses
1.61\% fewer visual tokens for final decoding. In the separate stage ablation,
Full PSP makes 647 correct predictions (Table~\ref{tab:psp-internal-hr4k}).

\paragraph{Prior and role allocation.}
We vary the size prior and the coverage constraint one at a time for
Qwen2.5-VL on V* and InternVL3 on HR-Bench-4K (Tables~\ref{tab:psp-internal}
and~\ref{tab:psp-internal-hr4k}). Within each comparison we fix the
role-tagged candidates, evidence scores, renderer, and decoder.

The \emph{uniform size prior} assigns equal probability to each witness-set
size, $P(|W_r|=k)=1/n_r$, so that
$\pi_r(W)=[n_r\binom{n_r}{|W|}]^{-1}$. Selection still minimizes the total
number of crops under the joint constraint. The \emph{independent roles}
variant keeps the default posterior and selects the shortest odds-ranked
prefix satisfying $g_r(T_{r,k})>1/2$ for each role separately. It then
combines these prefixes. \emph{Opt. match} reports the percentage of
packets that match the optimum under the Full-PSP objective.

\begin{table}[t]
\centering
\begingroup
\scriptsize
\setlength{\tabcolsep}{0.35pt}
\renewcommand{\arraystretch}{1.16}
\begin{tabularx}{\columnwidth}{@{}>{\raggedright\arraybackslash}p{.255\columnwidth}*{6}{>{\centering\arraybackslash}X}@{}}
\toprule
Selector & \multicolumn{3}{c}{Answer acc. (\%)} & \multirow{2}{*}{\shortstack[c]{Avg.\\crops $\downarrow$}} & \multirow{2}{*}{\shortstack[c]{GT@50\\$\uparrow$}} & \multirow{2}{*}{\shortstack[c]{Opt.\\match}}\\
\cmidrule(lr){2-4}
& Attribute & Spatial & Overall & & & \\
\midrule
All HSAR crops     & 97.4 & 85.5 & 92.7 & 3.16 & \textbf{96.3} & 52.9\\
Uniform size prior & \textbf{98.3} & 86.8 & 93.7 & 1.99 & 95.5 & 80.1\\
Independent roles  & \textbf{98.3} & \textbf{89.5} & \textbf{94.8} & \textbf{1.66} & 95.1 & 97.4\\
\rowcolor{rtpshade}
\textbf{Full PSP} & \textbf{98.3} & \textbf{89.5} & \textbf{94.8} & 1.71 & 95.5 & \textbf{100.0}\\
\bottomrule
\end{tabularx}
\endgroup
\caption{PSP selector ablation on Qwen2.5-VL and V*. Attribute and spatial
questions number 115 and 76, respectively. All selectors reuse 604 role-tagged
HSAR candidates and frozen odds. GT@50 (\%) uses 245 annotated boxes.
Opt. match (\%) is evaluated on all 191 questions under the Full-PSP objective.
Avg. crops counts role-tagged records before renderer coalescing.}
\label{tab:psp-internal}
\end{table}

\begin{table}[t]
\centering
\begingroup
\footnotesize
\setlength{\tabcolsep}{0.65pt}
\renewcommand{\arraystretch}{1.16}
\begin{tabularx}{\columnwidth}{@{}>{\raggedright\arraybackslash}p{.285\columnwidth}*{5}{>{\centering\arraybackslash}X}@{}}
\toprule
Selector & \multicolumn{3}{c}{Answer acc. (\%)} & \multirow{2}{*}{\shortstack[c]{Avg.\\crops $\downarrow$}} & \multirow{2}{*}{\shortstack[c]{Opt.\\match}}\\
\cmidrule(lr){2-4}
& Single & Cross & Overall & & \\
\midrule
All HSAR crops     & 89.3 & 62.0 & 75.6 & 14.46 & 13.5\\
Uniform size prior & 91.5 & 67.3 & 79.4 & 4.81 & 65.0\\
Independent roles  & \textbf{92.0} & 68.8 & 80.4 & \textbf{4.09} & 96.5\\
\rowcolor{rtpshade}
\textbf{Full PSP} & \textbf{92.0} & \textbf{69.8} & \textbf{80.9} & 4.15 & \textbf{100.0}\\
\bottomrule
\end{tabularx}
\endgroup
\caption{PSP ablation in the InternVL3 HR-Bench-4K stage run
(400 Single and 400 Cross records). All selectors reuse the same 11,568
role-tagged HSAR candidates and isolated-crop odds. HR-Bench provides
no localization boxes. We evaluate Opt. match (\%) on all 800 records
under the Full-PSP objective.}
\label{tab:psp-internal-hr4k}
\end{table}

Compared with the uniform size prior, Full PSP gains 1.0 pp overall on V*
and 1.5 pp on HR-Bench-4K, using 0.28 and 0.66 fewer crops per question,
respectively. The gains are 2.6 pp on V* Spatial and 2.5 pp on HR-Bench Cross.
Full PSP retains the same V* accuracy as independent role selection while
meeting the joint condition on every packet; the independent rule leaves
5 of 100 non-singleton packets at or below the threshold. On HR-Bench-4K,
Full PSP gains 1.0 pp on Cross and 0.5 pp overall with 0.06 more crops per
record.

\Needspace{17\baselineskip}
\paragraph{Joint crop allocation.}
On HR-Bench-4K with InternVL3, independent role selection already
satisfies $G(A)>0.5$ on 772 of 800 records. Full PSP selects the same
crops on all 772 (Table~\ref{tab:joint-condition}).

\Needspace{13\baselineskip}
\begin{center}
\centering
\begingroup
\scriptsize
\setlength{\tabcolsep}{0.45pt}
\renewcommand{\arraystretch}{1.20}
\begin{tabular}{@{}>{\centering\arraybackslash}m{.245\columnwidth}>{\centering\arraybackslash}m{.070\columnwidth}>{\centering\arraybackslash}m{.130\columnwidth}>{\centering\arraybackslash}m{.145\columnwidth}>{\centering\arraybackslash}m{.145\columnwidth}>{\centering\arraybackslash}m{.105\columnwidth}>{\centering\arraybackslash}m{.100\columnwidth}@{}}
\toprule
\shortstack[c]{Independent roles\\joint condition} & $n$ & \shortstack[c]{Identical\\packets} & \shortstack[c]{Ind.\\acc. (\%)} & \shortstack[c]{Full PSP\\acc. (\%)} & \shortstack[c]{$\Delta$\\(pp)} & \shortstack[c]{Full\\win/loss}\\
\midrule
Satisfies $G(A)>0.5$ & 772 & 772/772 & 81.9 & 81.9 & 0.0 & 0/0\\
Violates $G(A)>0.5$  & 28  & 0/28    & 39.3 & 53.6 & \textbf{+14.3} & \textbf{4/0}\\
\bottomrule
\end{tabular}
\endgroup
\captionof{table}{Independent roles versus Full PSP in the frozen
InternVL3 HR-Bench-4K stage run. The condition is evaluated under the fixed
Full-PSP posterior before answer decoding. Identical packets contain
the same role-tagged crops.}
\label{tab:joint-condition}
\end{center}

The remaining 28 records come from seven cross-instance questions, each
with four answer orders. Full PSP allocates all 48 additional role-tagged
crops to these records, raising accuracy from 39.3\% to 53.6\%. It corrects
four predictions across two questions without introducing new errors.

\paragraph{Odds-until-majority prefixes.}
The global-prefix control adds candidates in descending odds order until
$G(A)>0.5$, using the same evidence scores and posterior constraint. We test it both
from an empty packet and from a packet initialized with the top crop of each
role. Both variants give the same correct-answer counts in these two settings:
\begin{center}
\begingroup
\footnotesize
\setlength{\tabcolsep}{4pt}
\begin{tabular}{@{}llrr@{}}
\toprule
Data & Model & Prefix & Full PSP \\
\midrule
ZoomBench & Qwen2.5 & 380/606 & 380/606 \\
TreeBench & InternVL3 & 143/322 & 142/322 \\
\bottomrule
\end{tabular}
\endgroup
\captionof{table}{Correct answers for the two odds-until-majority prefix
variants and Full PSP. Both prefix initializations give the reported counts.}
\label{tab:majority-prefix}
\end{center}
These comparisons use the same HSAR candidates, isolated odds, renderer,
and decoder. The prefix rules follow a global greedy order, whereas
Full PSP solves for the smallest allocation across roles satisfying the
same posterior constraint.

\subsection{Prior and Odds Sensitivity}
With candidates and decoding fixed, InternVL3 accuracy under the tested priors
and odds transforms differs from the default by less than 1 pp on each
benchmark, even when the selected crop sets change
(Table~\ref{tab:posterior-sensitivity}).

\begin{table}[H]
\centering
\footnotesize
\setlength{\tabcolsep}{3pt}
\begin{tabular}{@{}lrrrrr@{}}
\toprule
Data & $n$ & Original & Uniform & $B_i^{0.5}$ & $B_i^2$ \\
\midrule
V*        & 191 & 181 & 180 & 180 & 181 \\
TreeBench & 322 & 142 & 143 & 140 & 145 \\
ZoomBench & 606 & 384 & 379 & 378 & 385 \\
\bottomrule
\end{tabular}
\caption{Correct answers in the InternVL3 prior and odds controls.
Original uses the default posterior in each control run. Uniform uses the
uniform size prior defined in the selector ablation; the power transforms
preserve the odds ranking.}
\label{tab:posterior-sensitivity}
\end{table}

To test how repeated evidence affects selection, we duplicate the
highest-odds crop for each role and map each copy back to its original
crop after selection. Among questions with isolated observations, the
set of distinct crops changes on 39/163 V*, 121/315 TreeBench, and
177/572 ZoomBench questions.

\subsection{Paired Accuracy Comparisons}
\label{app:paired-accuracy}
We compare predictions on matched evaluation records. The Qwen3/V* pair
is from Table~\ref{tab:main}; the Qwen2.5 and InternVL3 HiDe predictions on
V* are local reproductions. The transfer comparisons follow
Table~\ref{tab:fixed-preset-transfer}. The stage tests cover the nine V*
and HR-Bench settings in Table~\ref{tab:module-ablation-supp}.

\begin{table}[t]
\centering
\scriptsize
\setlength{\tabcolsep}{2pt}
\begin{tabular}{@{}llrrlrr@{}}
\toprule
Data & Model & Correct & F/R & $\Delta$ [95\% CI] & $p$ & $p_{\rm H}$ \\
\midrule
\multicolumn{7}{@{}l}{\emph{HiDe $\to$ RTP}} \\
V*    & Qwen2.5$^{\dagger}$ & $175\to181$ & 10/4  & $3.14\,[-0.52,6.81]$ & .1796 & .1796 \\
V*    & Qwen3               & $175\to182$ & 9/2   & $3.66\,[0.52,7.33]$  & .0654 & .1309 \\
V*    & InternVL3$^{\dagger}$& $173\to182$ & 11/2  & $4.71\,[1.05,8.38]$  & .0225 & .0674 \\
Zoom  & Qwen2.5             & $355\to380$ & 64/39 & $4.13\,[0.84,7.44]$  & .0165 & .0990 \\
Zoom  & InternVL3           & $375\to384$ & 54/45 & $1.49\,[-1.80,4.75]$ & .4216 & 1.000 \\
Tree  & Qwen2.5             & $127\to129$ & 19/17 & $0.62\,[-3.10,4.32]$ & .8679 & 1.000 \\
Tree  & InternVL3           & $136\to142$ & 25/19 & $1.86\,[-2.19,5.88]$ & .4514 & 1.000 \\
\midrule
\multicolumn{7}{@{}l}{\emph{HSAR $\to$ RTP}} \\
V*    & Qwen2.5   & $177\to181$ & 6/2   & $2.09\,[-0.52,5.24]$ & .2891 & 1.000 \\
V*    & Qwen3     & $178\to182$ & 4/0   & $2.09\,[0.52,4.19]$  & .1250 & .7500 \\
V*    & InternVL3 & $174\to182$ & 10/2  & $4.19\,[1.05,7.85]$  & .0386 & .2700 \\
4K    & Qwen2.5   & $636\to636$ & 9/9   & $0.00\,[-1.52,1.63]$ & 1.000 & 1.000 \\
4K    & Qwen3     & $657\to662$ & 13/8  & $0.63\,[-0.73,2.11]$ & .4977 & 1.000 \\
4K    & InternVL3 & $605\to647$ & 64/22 & $5.25\,[1.92,8.88]$  & .0039 & .0352 \\
8K    & Qwen2.5   & $633\to636$ & 13/10 & $0.38\,[-1.19,2.04]$ & .7671 & 1.000 \\
8K    & Qwen3     & $651\to652$ & 12/11 & $0.13\,[-1.58,1.83]$ & 1.000 & 1.000 \\
8K    & InternVL3 & $599\to641$ & 61/19 & $5.25\,[1.65,8.99]$  & .0060 & .0478 \\
\bottomrule
\end{tabular}
\caption{Paired accuracy differences and intervals in pp. F/R gives fixes and
regressions. The denominators are 191 for V*, 800 per HR-Bench resolution,
606 for ZoomBench and 322 for TreeBench. $^{\dagger}$Local HiDe reproductions.
$p_{\rm H}$ is the Holm-adjusted exact $p$-value.}
\label{tab:paired-accuracy}
\end{table}

The pointwise 95\% intervals use a paired image-cluster percentile
bootstrap with 50,000 draws for HiDe on V* and 20,000 for transfer and
stage comparisons. HR-Bench has 177 image clusters at 4K and 151 at 8K.
Exact two-sided tests flip differences by image cluster, yielding the
exact McNemar test on V*, where every record has a distinct image.
We apply Holm adjustment within three comparison families: the three V*
HiDe pairs, the eight transfer pairs (RTP against Base and HiDe in four
settings), and the nine stage pairs.

\Needspace{10\baselineskip}
\section{Interference Analysis}
\label{sec:complete-psp-purification}
We use Qwen2.5-VL on the 169 V* questions whose sidecar annotations cover
all target roles: all 115 attribute questions have one annotated target,
and 54 spatial questions have both targets annotated. The other 22 spatial
questions provide only one target box. The retained subset contains 223
boxes; its IDs are in \texttt{data/vstar\_injection\_ids.csv}.
We center a $224\times224$ crop on each annotated box, shifting it at
image boundaries to preserve its size. When we inject $k>0$ distractors, PSP
scores each crop for every role. We take the union of the crops selected across roles,
so a crop selected for both roles is rendered and counted once.
Before and after pruning, the answerer receives the original image and
a compact LPD of the crops. We keep the renderer, answer prompt, greedy
decoder, and parser fixed.

\subsection{More Crops, More Interference}
For each of the three seeds in Appendix~\ref{app:reproducibility}, we
add the first $k$ random $224\times224$ crops. These crops overlap
neither the GT crops nor one another. Table~\ref{tab:psp-dose} reports
means and standard deviations across streams. Per-seed accuracies are in
\texttt{data/random\_crop\_seed\_accuracy.csv}. The clean
packet averages 1.32 GT-centered crops per question. Its accuracy of
98.22\% serves as the common reference at $k=0$.
At $k=8$, unpruned accuracy falls to 85.40\%, while PSP raises it to
97.83\% and retains 99.40\% of GT crops.

\begin{table*}[!t]
\centering
\begingroup
\footnotesize
\setlength{\tabcolsep}{0.55pt}
\renewcommand{\arraystretch}{1.12}
\begin{tabularx}{\textwidth}{c *{12}{>{\centering\arraybackslash}X}}
\toprule
& \multicolumn{2}{c}{Unpruned accuracy (\%)} &
\multicolumn{2}{c}{PSP accuracy (\%)} &
\multicolumn{2}{c}{Gain (pp)} &
\multicolumn{2}{c}{Avg. crops} &
\multicolumn{2}{c}{Random removed (\%)} &
\multicolumn{2}{c}{GT retained (\%)}\\
\cmidrule(lr){2-3}\cmidrule(lr){4-5}\cmidrule(lr){6-7}\cmidrule(lr){8-9}\cmidrule(lr){10-11}\cmidrule(lr){12-13}
$k$ & Mean & SD & Mean & SD & Mean & SD & Input & PSP & Mean & SD & Mean & SD\\
\midrule
0 & 98.22 & 0.00 & --- & --- & --- & --- & 1.32 & --- & --- & --- & --- & ---\\
1 & 90.73 & 2.67 & \textbf{98.03} & 0.34 & +7.30 & 2.98 & 2.32 & \textbf{1.37} & 95.27 & 0.59 & 100.00 & 0.00\\
2 & 89.94 & 1.02 & \textbf{97.63} & 0.59 & +7.69 & 0.59 & 3.32 & \textbf{1.40} & 96.06 & 1.33 & 100.00 & 0.00\\
3 & 87.38 & 2.80 & \textbf{97.44} & 0.34 & +10.06 & 2.58 & 4.32 & \textbf{1.42} & 96.65 & 0.86 & 99.70 & 0.26\\
4 & 87.18 & 0.90 & \textbf{97.24} & 0.34 & +10.06 & 0.59 & 5.32 & \textbf{1.44} & 96.84 & 0.37 & 99.70 & 0.26\\
5 & 86.98 & 1.78 & \textbf{97.63} & 1.02 & +10.65 & 2.71 & 6.32 & \textbf{1.47} & 96.96 & 0.45 & 99.70 & 0.26\\
6 & 86.00 & 1.23 & \textbf{97.63} & 0.59 & +11.64 & 1.49 & 7.32 & \textbf{1.47} & 97.37 & 0.21 & 99.40 & 0.26\\
7 & 87.57 & 1.57 & \textbf{97.83} & 0.34 & +10.26 & 1.37 & 8.32 & \textbf{1.50} & 97.30 & 0.08 & 99.40 & 0.26\\
8 & 85.40 & 1.23 & \textbf{97.83} & 0.34 & +12.43 & 1.57 & 9.32 & \textbf{1.50} & 97.58 & 0.09 & 99.40 & 0.26\\
\bottomrule
\end{tabularx}
\endgroup
\caption{Fixed-evidence random-crop purification curve across three seeds.
SDs for percentages are in pp. Random removal is the percentage of injected
crops rejected by PSP. GT retention is the percentage of fixed GT-centered
crops retained.}
\label{tab:psp-dose}
\end{table*}

\subsection{Effects of Crop Content at Fixed Geometry}
All four conditions share five crop slots, their locations and order, LPD
geometry, and decoding. Real uses crops from the target image. Blank uses
constant gray patches, Patch-shuffled rearranges local patches from Real,
and Layout-matched donor uses natural crops from other images at the same
normalized locations. Table~\ref{tab:psp-semantic-summary} reports the aggregate results.
Per-seed accuracies are in \texttt{data/pixel\_control\_seed\_accuracy.csv}.

Blank crops lower accuracy relative to the 98.22\% clean reference. Compared
with Real, accuracy is higher by 2.76 pp for Blank (95\% CI $[0.52,5.01]$ pp)
and 1.78 pp for Patch-shuffled ($[0.31,3.25]$ pp). The donor contrast is
$-0.99$ pp ($[-3.23,1.26]$ pp). The Blank and Patch-shuffled comparisons suggest that crop
content contributes to the loss alongside the added visual input.
PSP improves accuracy in all four conditions. Its largest mean gain is
10.65 pp for Real, where it retains 99.70\% of GT crops
(Table~\ref{tab:psp-semantic-summary}).

\begin{table*}[!t]
\centering
\begingroup
\footnotesize
\setlength{\tabcolsep}{0.25pt}
\renewcommand{\arraystretch}{1.12}
\begin{tabularx}{\textwidth}{@{}>{\raggedright\arraybackslash}p{.18\textwidth}*{12}{>{\centering\arraybackslash}X}@{}}
\toprule
& \multicolumn{2}{c}{Unpruned acc. (\%)} &
\multicolumn{2}{c}{PSP acc. (\%)} &
\multicolumn{2}{c}{Gain (pp)} &
\multicolumn{2}{c}{Avg. crops} &
\multicolumn{2}{c}{Random removed (\%)} &
\multicolumn{2}{c}{GT retained (\%)}\\
\cmidrule(lr){2-3}\cmidrule(lr){4-5}\cmidrule(lr){6-7}\cmidrule(lr){8-9}\cmidrule(lr){10-11}\cmidrule(lr){12-13}
Condition & Mean & SD & Mean & SD & Mean & SD & Input & PSP & Mean & SD & Mean & SD\\
\midrule
Real & 86.98 & 1.78 & \textbf{97.63} & 1.02 & +10.65 & 2.71 & 6.32 & \textbf{1.47} & 96.96 & 0.45 & 99.70 & 0.26\\
Blank & 89.74 & 1.71 & \textbf{95.86} & 0.59 & +6.11 & 2.24 & 6.32 & \textbf{1.77} & 91.01 & 0.00 & 100.00 & 0.00\\
Patch-shuffled & 88.76 & 1.18 & \textbf{97.63} & 1.02 & +8.88 & 0.59 & 6.32 & \textbf{1.52} & 96.02 & 0.76 & 99.85 & 0.26\\
Layout-matched donor & 86.00 & 1.71 & \textbf{95.86} & 1.02 & +9.86 & 1.49 & 6.32 & \textbf{1.51} & 95.82 & 1.17 & 98.95 & 0.26\\
\bottomrule
\end{tabularx}
\endgroup
\caption{Aggregate semantic-control results across three seeds. SDs for
percentages are in pp. Input and PSP denote packet size before and after
PSP, respectively.}
\label{tab:psp-semantic-summary}
\end{table*}

\section{PSP with Other Candidate Generators}
\label{app:psp-performance}
\subsection{HiDe Plug-in}
\label{app:hide-plugin}
We apply PSP to the crop candidates from the Qwen2.5 HiDe TAD/LPD front-end,
using HiDe's rendering and decoder. The total number of components falls from
1,593 to 1,289 (8.34 to 6.75 crops per question), and accuracy rises from
91.10\% to 93.72\%.
For the transfer comparisons in Table~\ref{tab:fixed-preset-transfer},
Qwen2.5 HiDe+PSP uses HiDe's answer when proposals cannot be mapped to roles
(37 ZoomBench and 15 TreeBench questions).

\Needspace{7\baselineskip}
\begin{table*}[!t]
\centering
\begingroup
\footnotesize
\setlength{\tabcolsep}{1.6pt}
\renewcommand{\arraystretch}{1.10}
\begin{tabular*}{\textwidth}{@{\extracolsep{\fill}}c*{12}{c}@{}}
\toprule
& \multicolumn{4}{c}{Qwen2.5-VL-7B} & \multicolumn{4}{c}{Qwen3-VL-8B} & \multicolumn{4}{c}{InternVL3-8B}\\
\cmidrule(lr){2-5}\cmidrule(lr){6-9}\cmidrule(lr){10-13}
& \multicolumn{2}{c}{Accuracy (\%)} & \multicolumn{2}{c}{Avg. crops}
& \multicolumn{2}{c}{Accuracy (\%)} & \multicolumn{2}{c}{Avg. crops}
& \multicolumn{2}{c}{Accuracy (\%)} & \multicolumn{2}{c}{Avg. crops}\\
\cmidrule(lr){2-3}\cmidrule(lr){4-5}\cmidrule(lr){6-7}\cmidrule(lr){8-9}\cmidrule(lr){10-11}\cmidrule(lr){12-13}
$\alpha$ & Before & PSP & Before & PSP & Before & PSP & Before & PSP & Before & PSP & Before & PSP\\
\midrule
0 & 78.01 & 78.01 & 1.40 & 1.40 & 84.29 & 84.29 & 1.40 & 1.40 & 80.63 & 80.63 & 1.40 & 1.40\\
0.1 & 84.29 & \textbf{89.01} & 3.54 & 1.65 & 90.05 & \textbf{92.67} & 4.47 & 1.55 & 91.10 & \textcolor{capacityblue}{\textbf{94.24}} & 7.99 & 2.33\\
0.2 & 88.48 & \textbf{92.67} & 2.89 & 1.60 & 90.58 & \textbf{91.62} & 4.14 & 1.65 & 91.62 & \textcolor{capacityblue}{\textbf{94.24}} & 6.65 & 2.24\\
0.3 & 90.05 & \textbf{93.19} & 2.52 & 1.54 & 92.67 & \textbf{94.24} & 3.73 & 1.62 & 89.53 & \textbf{91.10} & 5.50 & 2.10\\
0.4 & 92.15 & \textcolor{capacityblue}{\textbf{93.72}} & 2.27 & 1.57 & \textcolor{capacityblue}{\textbf{94.76}} & 94.24 & 3.10 & 1.61 & 87.96 & \textbf{91.10} & 4.24 & 1.84\\
0.5 & 90.58 & \textcolor{capacityblue}{\textbf{93.72}} & 2.04 & 1.53 & 91.62 & \textbf{93.19} & 2.68 & 1.50 & 90.58 & \textbf{93.19} & 3.43 & 1.71\\
0.6 & 92.15 & \textbf{93.19} & 1.85 & 1.51 & 91.62 & \textbf{92.15} & 2.27 & 1.47 & 87.96 & \textbf{89.53} & 2.78 & 1.60\\
0.7 & 89.01 & \textbf{90.58} & 1.76 & 1.50 & 89.01 & \textbf{90.58} & 1.96 & 1.46 & \textbf{85.34} & 84.29 & 2.41 & 1.57\\
0.8 & 88.48 & \textbf{89.01} & 1.62 & 1.47 & 89.01 & 89.01 & 1.76 & 1.47 & 80.10 & \textbf{82.20} & 1.93 & 1.47\\
0.9 & 85.86 & \textbf{86.91} & 1.51 & 1.42 & \textbf{85.34} & 84.82 & 1.58 & 1.42 & \textbf{72.25} & 71.73 & 1.64 & 1.42\\
\bottomrule
\end{tabular*}
\endgroup
\caption{Attention-only threshold sweep on V*. We decode the full
packet and its PSP subset using their LPD renderings. Bold marks the better
accuracy in each pair, and blue marks each model's peak.}
\label{tab:psp-alpha-accuracy}
\end{table*}

\subsection{Across Attention Thresholds}
\label{app:attention-thresholds}
We sweep $\alpha$ on fixed attention maps with LPD-only decoding and no
component cap. PSP reduces the mean crop count at all nine nonzero
thresholds for each backbone (Table~\ref{tab:psp-alpha-accuracy}).
Compared with decoding all attention-selected crops, PSP improves accuracy
at all nine thresholds for Qwen2.5, six for Qwen3, and seven for InternVL3.
On Qwen3, accuracy rises from 92.67\%
to 94.24\% at $\alpha=0.3$ and falls from 94.76\% to 94.24\% at $\alpha=0.4$.

\section{Validation-Set Hyperparameter Selection}
\label{app:validation}
We select the global HSAR residual-fusion strength on 300 distinct RefCOCO+
validation images, with one referring expression per image and 100 images in
each of three target-area strata. The manifest is disjoint from the 300-image
pilot and the answer benchmarks. We score the generated candidates against
the RefCOCO+ target boxes, before crop observation or answer decoding.

Before the formal run, we freeze the selection rule
\begin{equation}
\lambda^*=\arg\max_{\lambda}\;
H\!\left(\mathrm{LocAcc@0.5}_{\lambda},\,
\mathrm{GT@50}_{\lambda},\,1-\bar{\rho}_{\lambda}\right),
\label{eq:lambda-selection}
\end{equation}
where $H$ is the unweighted harmonic mean, $\bar{\rho}$ is the union area of
the candidate boxes divided by image area, LocAcc@0.5 requires at least one
candidate with IoU at least $0.5$ to the target, and GT@50 requires the union
of candidates to cover at least $50\%$ of the target (IoG). All three
arguments of $H$ are unit-interval fractions; the table reports their
percentage forms. Exact ties are broken by smaller $\bar{\rho}$ and then
smaller $\lambda$.

The aggregate validation criterion selects the shared $\lambda=0.6$
(Table~\ref{tab:lambda-external}). The per-backbone results in
Table~\ref{tab:lambda-per-model} show that increasing $\lambda$ raises GT@50
and candidate area for every backbone, while localization accuracy peaks at
different values. All settings reuse the same cached $A_{\sigma}$ and $S$ maps
and are evaluated on one NVIDIA RTX 4080 SUPER vGPU-32GB instance.

\begin{table*}[t]
\centering
\begingroup
\footnotesize
\setlength{\tabcolsep}{2.6pt}
\renewcommand{\arraystretch}{1.14}
\begin{tabularx}{\textwidth}{c *{4}{>{\centering\arraybackslash}X}}
\toprule
$\lambda$ & \shortstack[c]{Loc. acc.\\@0.5 (\%)} & \shortstack[c]{GT@50\\(\%)} & \shortstack[c]{Union area\\(\%)} & \shortstack[c]{Utility\\(\%)}\\
\midrule
0.0 & 15.44 & 38.78 & 14.85 & 29.33\\
0.2 & 17.56 & 45.56 & 17.51 & 32.95\\
0.4 & 18.67 & 54.00 & 21.62 & 35.36\\
\rowcolor{rtpshade}
\textbf{0.6} & \textbf{20.00} & 65.22 & 29.21 & \textbf{37.76}\\
0.8 & 19.11 & 79.67 & 42.98 & 36.40\\
1.0 & 18.11 & \textbf{91.33} & 64.79 & 31.72\\
\bottomrule
\end{tabularx}
\endgroup
\caption{Validation-set (RefCOCO+) selection of the global residual-fusion
strength. Values aggregate 300 fixed validation images over the three frozen
backbones. Loc. acc. measures target-box localization; union area is
$\bar{\rho}$. Utility is the percentage form of Eq.~\ref{eq:lambda-selection}.}
\label{tab:lambda-external}
\end{table*}

\begin{table*}[!t]
\centering
\begingroup
\scriptsize
\setlength{\tabcolsep}{0.8pt}
\renewcommand{\arraystretch}{1.16}
\begin{tabularx}{\textwidth}{c *{9}{>{\centering\arraybackslash}X}}
\toprule
& \multicolumn{3}{c}{Qwen2.5-VL-7B} & \multicolumn{3}{c}{Qwen3-VL-8B} & \multicolumn{3}{c}{InternVL3-8B}\\
\cmidrule(lr){2-4}\cmidrule(lr){5-7}\cmidrule(lr){8-10}
$\lambda$ & \shortstack[c]{Loc. acc.\\@0.5} & GT@50 & Area &
\shortstack[c]{Loc. acc.\\@0.5} & GT@50 & Area &
\shortstack[c]{Loc. acc.\\@0.5} & GT@50 & Area\\
\midrule
0.0 & 21.67 & 47.67 & 16.06 & 20.67 & 61.33 & 23.33 & 4.00 & 7.33 & 5.14\\
0.2 & 21.67 & 54.67 & 18.63 & 24.00 & 69.00 & 27.23 & 7.00 & 13.00 & 6.67\\
0.4 & 24.67 & 65.67 & 22.52 & 24.00 & 78.00 & 33.19 & 7.33 & 18.33 & 9.16\\
\rowcolor{rtpshade}
0.6 & 22.67 & 74.33 & 30.20 & 21.67 & 87.33 & 43.06 & 15.67 & 34.00 & 14.37\\
0.8 & 20.33 & 86.33 & 43.82 & 16.00 & 96.67 & 60.04 & 21.00 & 56.00 & 25.07\\
1.0 & 15.00 & 95.00 & 67.98 & 11.67 & 100.00 & 82.34 & 27.67 & 79.00 & 44.06\\
\bottomrule
\end{tabularx}
\endgroup
\caption{Per-backbone validation-set curves for the global residual-fusion
strength. Metrics are percentages on the same fixed RefCOCO+ manifest.
Area is the candidate-box union divided by image area. The gray row marks the
globally selected $\lambda=0.6$.}
\label{tab:lambda-per-model}
\end{table*}
\section{Hyperparameter Sensitivity Analysis}
\label{app:sensitivity}
After selecting $\lambda$ on RefCOCO+, we sweep
$\lambda\in\{0,0.2,0.4,0.6,0.8,1\}$ for Qwen2.5-VL and InternVL3 on all 191 V*
questions. We reuse the attention and semantic maps and rerun the remaining
pipeline. Both backbones reach their highest RTP accuracy at $\lambda=0.6$
in this sweep (Table~\ref{tab:lambda}). Increasing $\lambda$ to 0.8 raises
GT@50 and expands HSAR packets from 3.16 to 37.55 crops for Qwen2.5 and from
9.58 to 38.30 for InternVL3.

\begin{table*}[t]
\centering
\begingroup
\footnotesize
\setlength{\tabcolsep}{1.35pt}
\renewcommand{\arraystretch}{1.14}
\begin{tabularx}{\textwidth}{c *{10}{>{\centering\arraybackslash}X}}
\toprule
& \multicolumn{5}{c}{Qwen2.5-VL-7B} & \multicolumn{5}{c}{InternVL3-8B}\\
\cmidrule(lr){2-6}\cmidrule(lr){7-11}
& \multicolumn{2}{c}{Answer accuracy (\%)} & \multicolumn{2}{c}{Avg. crops} &
\multicolumn{1}{c}{GT@50 (\%)} &
\multicolumn{2}{c}{Answer accuracy (\%)} & \multicolumn{2}{c}{Avg. crops} &
\multicolumn{1}{c}{GT@50 (\%)}\\
\cmidrule(lr){2-3}\cmidrule(lr){4-5}\cmidrule(lr){7-8}\cmidrule(lr){9-10}
$\lambda$ & HSAR & RTP & HSAR & RTP & & HSAR & RTP & HSAR & RTP & \\
\midrule
0 & 89.53 & 91.10 & 1.76 & 1.50 & 91.43 & 87.43 & 89.01 & 2.78 & 1.60 & 84.49\\
0.2 & 93.19 & 92.67 & 1.84 & 1.49 & 93.88 & 89.01 & 90.05 & 3.19 & 1.69 & 88.57\\
0.4 & 93.19 & 94.24 & 1.95 & 1.51 & 94.29 & 90.58 & 92.15 & 4.25 & 1.88 & 90.20\\
\rowcolor{rtpshade}
0.6 & 92.67 & \textbf{94.76} & 3.16 & 1.71 & 96.33 & 91.10 & \textbf{95.29} & 9.58 & 2.87 & 93.88\\
0.8 & 85.86 & 92.67 & 37.55 & 5.98 & 97.96 & 90.58 & 94.76 & 38.30 & 9.31 & 98.37\\
1 & 83.25 & 83.25 & 124.27 & 16.00 & 99.59 & 85.34 & 88.48 & 103.98 & 24.19 & 99.18\\
\bottomrule
\end{tabularx}
\endgroup
\caption{Sensitivity to the hidden-state residual strength on all V* questions.
Answer accuracy and GT@50 are percentages. Avg. crops reports the Stage-I
HSAR packet and PSP-retained packet separately. GT@50 uses the 245 available
sidecar regions. Bold marks the highest RTP accuracy for each backbone.}
\label{tab:lambda}
\end{table*}

\section{Hidden-State Depth Analysis}
\label{app:layer-selection}
RTP uses one intermediate attention layer for spatial routing and samples
hidden states at early, middle, and late depths. Prior work describes
layer-dependent representations in language models
\citep{jawahar2019bert,tenney2019bert,vig2019attention}, vision models
\citep{raghu2021vit}, and vision-language models
\citep{ilinykh2021vision,kaduri2025vision}. We compare coverage across depths
with the attention route held fixed.

\subsection{Empirical Layer-Depth Diagnostic}
\label{sec:layer-depth-diagnostic}
We fix attention routing, thresholding, smoothing, residual strength,
roles, and rendering. For Qwen2.5-VL-7B, we evaluate all 29 hidden states on 191 V*
questions (267 role-specific forward passes). These include the input
embeddings and the outputs of all 28 decoder layers. We also
evaluate the three-layer configuration on Qwen3 and InternVL3 under
the same protocol.

On Qwen2.5, layer 15 and the 7/15/23 fusion both reach 96.33\% GT@50,
with mean coverage of 95.25\% and 95.57\%, respectively. The relative
advantage of individual layers varies across questions. Layers 7 and 23
achieve higher \mbox{coverage} than layer 15 on 12 and 6 questions, respectively.
By combining these representations, HSAR matches or exceeds the best
coverage among the three individual layers on 182 of 191 questions (95.3\%).

\paragraph{Layer Fusion on Questions with Many Candidates.}
We further examine the contribution of early and late hidden states on
HR-Bench-4K. For each backbone, we select the 20 Single and 20 Cross
questions with the largest candidate sets among those answered correctly
by three-layer HSAR, retaining one example per question group.

Removing the early and late layers changes one correct answer to an
incorrect one for Qwen3 and two for InternVL3. On these same questions,
three-layer fusion uses fewer crops than the middle layer alone, averaging
17.93 versus 19.23 crops per question for Qwen3 and 32.20 versus 39.45
for InternVL3.

\section{Model Capacity}
\label{sec:capacity}
We compare the frozen Qwen2.5-VL 3B and 7B checkpoints by allowing each
to localize independently, then giving both identical LPD inputs or
matched distractors. This separates differences in candidate generation
from differences in how the checkpoints use the supplied evidence.

\subsection{Localization Capacity}
On all 191 V* questions, 3B and 7B generate their own Gaussian-smoothed
attention maps and round the candidate boxes to image pixels. Both use the
7B-derived role strings, attention layer 15, $\sigma=3$, zero semantic
residual, 8-connected components, and a cap of 100 candidates per role.
The sidecar GT boxes are used to score the resulting candidates
(Table~\ref{tab:capacity-localization}).

\begin{table*}[!tbp]
\centering
\begingroup
\centering
\footnotesize
\setlength{\tabcolsep}{1.2pt}
\renewcommand{\arraystretch}{1.16}
\begin{tabularx}{\textwidth}{c *{8}{>{\centering\arraybackslash}X}}
\toprule
& \multicolumn{4}{c}{Localization quality} &
\multicolumn{4}{c}{Candidate packet} \\
\cmidrule(lr){2-5}\cmidrule(lr){6-9}
& \multicolumn{2}{c}{GT@50 (\%)} & \multicolumn{2}{c}{Mean GT coverage (\%)} &
\multicolumn{2}{c}{Avg. LPD area (\%)} & \multicolumn{2}{c}{Avg. crops} \\
\cmidrule(lr){2-3}\cmidrule(lr){4-5}\cmidrule(lr){6-7}\cmidrule(lr){8-9}
$\alpha$ & 3B & 7B & 3B & 7B & 3B & 7B & 3B & 7B \\
\midrule
0.1 & 99.59 & 99.18 & 99.59 & 99.18 & 37.24 & 19.22 & 3.15 & 3.54 \\
0.2 & 98.78 & 98.78 & 98.78 & 98.69 & 20.92 & 10.80 & 3.03 & 2.89 \\
\midrule
0.3 & 96.73 & \textbf{98.37} & 96.71 & \textbf{98.19} & 12.76 & \textbf{6.57} & 2.91 & \textbf{2.52} \\
0.4 & 91.84 & \textbf{97.14} & 91.43 & \textbf{97.10} & 7.87 & \textbf{4.21} & 2.72 & \textbf{2.27} \\
0.5 & 87.76 & \textbf{96.33} & 87.00 & \textbf{95.41} & 4.92 & \textbf{2.89} & 2.51 & \textbf{2.04} \\
0.6 & 85.71 & \textbf{94.29} & 84.73 & \textbf{93.01} & 3.12 & \textbf{1.95} & 2.17 & \textbf{1.85} \\
0.7 & 81.22 & \textbf{91.43} & 79.59 & \textbf{90.13} & 1.93 & \textbf{1.23} & 1.96 & \textbf{1.76} \\
0.8 & 73.88 & \textbf{88.98} & 70.31 & \textbf{85.34} & 1.05 & \textbf{0.70} & 1.83 & \textbf{1.62} \\
0.9 & 57.55 & \textbf{74.69} & 53.56 & \textbf{70.77} & 0.44 & \textbf{0.32} & 1.58 & \textbf{1.51} \\
\bottomrule
\end{tabularx}
\endgroup
\caption{Attention-only localization on all 191 V* questions (245 available
GT boxes). GT@50 is the proportion of GT boxes for which the rendered-box union
covers at least 50\% of annotated area. Avg. LPD area is the rendered-box union
as a proportion of the source image, and Avg. crops is the retained component
count per question. $\alpha=0$ is omitted because both models return the full
image. For $\alpha\in\{0.3,0.4,\ldots,0.9\}$, bold identifies the favorable
model for each metric: higher coverage and lower area or crop count.}
\label{tab:capacity-localization}
\end{table*}

\begin{table*}[!tbp]
\centering
\begingroup
\centering
\footnotesize
\setlength{\tabcolsep}{5.0pt}
\renewcommand{\arraystretch}{1.16}
\begin{tabularx}{\textwidth}{c c *{3}{>{\centering\arraybackslash}X}}
\toprule
& Input packet & \multicolumn{2}{c}{Mean model accuracy} & \multicolumn{1}{c}{Absolute gap} \\
\cmidrule(lr){2-2}\cmidrule(lr){3-4}\cmidrule(lr){5-5}
Random crops $k$ & {Avg. crops} & {Qwen2.5-VL-3B} &
{Qwen2.5-VL-7B} & {7B $-$ 3B} \\
\midrule
0 & 1.32 & 84.02\% & \textbf{98.22\%} & +14.20 pp \\
2 & 3.32 & 81.07\% & \textbf{89.94\%} & +8.88 pp \\
4 & 5.32 & 78.70\% & \textbf{87.18\%} & +8.48 pp \\
6 & 7.32 & 78.11\% & \textbf{86.00\%} & +7.89 pp \\
8 & 9.32 & 77.12\% & \textbf{85.40\%} & +8.28 pp \\
\bottomrule
\end{tabularx}
\endgroup
\caption{Raw answer accuracy under matched fixed-$224$ random-crop
interference. Each entry is the mean over three seed-aligned crop streams. Each
packet contains the same GT crop(s), then appends $k$ nested random crops before
the common compact-LPD renderer. Accuracy is a percentage; bold marks the
higher value. PSP is not applied in this control.}
\label{tab:capacity-interference}
\end{table*}

\begin{figure*}[!tbp]
\centering
\includegraphics[width=\textwidth]{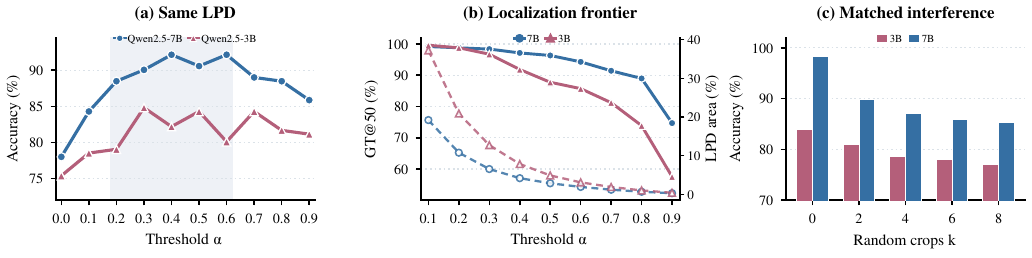}
\caption{Capacity controls for Qwen2.5-VL on V*. (a) With the same frozen LPD
and no original image, the 7B checkpoint attains higher accuracy. (b) With
independently generated attention-only maps, solid curves show GT@50 and dashed
open-marker curves show mean LPD area for $\alpha=0.1$--0.9; 3B has a less
concentrated localization frontier. (c) With the same strict-169 GT crops,
compact LPD, and three seed-aligned $224\times224$ nested crop sequences, 3B
has lower mean absolute accuracy at every interference level. Colors identify
the same checkpoint across panels.}
\label{fig:capacity-ceiling}
\end{figure*}

\begin{table*}[!t]
\centering
\begingroup
\footnotesize
\setlength{\tabcolsep}{4.0pt}
\renewcommand{\arraystretch}{1.14}
\begin{tabularx}{\textwidth}{c c *{3}{>{\centering\arraybackslash}X}}
\toprule
\multicolumn{2}{c}{Frozen input packet} & \multicolumn{3}{c}{Accuracy under exactly the same frozen LPD} \\
\cmidrule(lr){1-2}\cmidrule(lr){3-5}
{Avg. LPD area (\%)} & $\alpha$ & {Qwen2.5-VL-3B} & {Qwen2.5-VL-7B} & {7B $-$ 3B} \\
\midrule
100.00 & 0 & 75.39\% & \textbf{78.01\%} & +2.62 pp \\
19.22 & 0.1 & 78.53\% & \textbf{84.29\%} & +5.76 pp \\
10.80 & 0.2 & 79.06\% & \textbf{88.48\%} & +9.42 pp \\
6.57 & 0.3 & \textcolor{capacityblue}{\textbf{84.82\%}} & \textbf{90.05\%} & +5.24 pp \\
4.21 & 0.4 & 82.20\% & \textcolor{capacityblue}{\textbf{92.15\%}} & +9.95 pp \\
2.89 & 0.5 & 84.29\% & \textbf{90.58\%} & +6.28 pp \\
1.95 & 0.6 & 80.10\% & \textcolor{capacityblue}{\textbf{92.15\%}} & +12.04 pp \\
1.23 & 0.7 & 84.29\% & \textbf{89.01\%} & +4.71 pp \\
0.70 & 0.8 & 81.68\% & \textbf{88.48\%} & +6.81 pp \\
0.32 & 0.9 & 81.15\% & \textbf{85.86\%} & +4.71 pp \\
\bottomrule
\end{tabularx}
\endgroup
\caption{Frozen-LPD capacity control on all 191 V* questions. Both checkpoints
receive the same 7B-derived, \texttt{round()}-quantized LPD and no original
image. Avg. LPD area is the mean rendered-box union as a percentage of source
image area. Accuracy is a percentage; bold marks the higher checkpoint value,
and blue marks the maximum within each checkpoint column.}
\label{tab:capacity-frozen-lpd}
\end{table*}

At $\alpha=0.1$ and $0.2$, both checkpoints achieve similar GT@50,
but 3B covers roughly twice as much image area. At higher thresholds,
7B covers more of the target with a smaller crop area. For example, at $\alpha=0.5$,
mean GT coverage is 95.41\% for 7B and 87.00\% for 3B, while the crops
occupy 2.89\% and 4.92\% of the image, respectively. The coverage gap
reaches 17.21 pp at $\alpha=0.9$. The cap of 100 candidates per role did not affect this sweep.

\subsection{Capacity Under Matched Distractors}
For each of the three streams on the 169-question subset, the two checkpoints
share the GT-centered crops and the same nested $224\times224$ distractors,
LPD rendering, prompt, pixel budget, decoder, and parser. We report seed
means at $k\in\{0,2,4,6,8\}$ in Table~\ref{tab:capacity-interference}.

The 7B checkpoint leads by 14.20 pp on the clean packets and by 8.28 pp at
$k=8$. Accuracy drops by 6.90 pp for 3B and 12.82 pp for 7B between these
endpoints, from clean baselines of 84.02\% and 98.22\%, respectively.

\subsection{Accuracy on Identical Inputs}
At each threshold $\alpha\in\{0,0.1,\ldots,0.9\}$, we give both checkpoints
the same LPD derived from smoothed 7B attention, without the original
image. We use the same prompt, greedy decoder, and parser, and set the
processor's image-area limit to $16384\times28^2$ pixels for both models.
The 7B checkpoint leads at every threshold. It peaks at 92.15\% for
$\alpha=0.4$ and $0.6$, while 3B peaks at 84.82\% for $\alpha=0.3$. The
largest gap is 12.04 pp at $\alpha=0.6$
(Figure~\ref{fig:capacity-ceiling}, Table~\ref{tab:capacity-frozen-lpd}).

\newpage
\section{Timing Protocol}
\label{app:efficiency}
We profile HiDe and RTP with Qwen2.5-VL on the same 191 V* questions, using one
worker on an AutoDL RTX 4080 SUPER vGPU instance with 32~GiB of GPU memory.
We time inference after model loading and exclude artifact/cache I/O.
RTP time sums HSAR and PSP; the additional answer pass over the unpruned
Stage-I packet is used only for evaluation and is excluded. We measure
peak allocation over the whole process, with HSAR and PSP sharing the
loaded model.
The measured stage times are 547.4 s for HSAR and 406.6 s for PSP.
In a separate controlled profile, the unary prompt takes
0.071, 1.131, and 9.040 s to score 1, 16, and 128 crops at $224\times224$,
respectively. Each scored crop uses one observation forward pass, and
there is one final answer pass per question. If all roles contain one
candidate, the observation pass is skipped.

\FloatBarrier
\begin{figure*}[t]
\noindent\begin{minipage}{\textwidth}
\section{Failure Analysis and Limitations}
\label{app:failure-analysis}
\label{app:limitations}
The four cases trace errors to candidate acquisition, crop scoring, and
answer decoding. Red, blue, and green boxes mark GT, HSAR, and PSP regions,
respectively. For crops containing both a target and a distractor,
patch-level selection could help isolate the target evidence.
\medskip
\centering
\begingroup
\footnotesize
\setlength{\tabcolsep}{3pt}
\renewcommand{\arraystretch}{1.24}
\begin{tabular}{@{}>{\centering\arraybackslash}m{.23\textwidth}>{\centering\arraybackslash}m{.12\textwidth}>{\centering\arraybackslash}m{.10\textwidth}>{\centering\arraybackslash}m{.14\textwidth}>{\centering\arraybackslash}m{.34\textwidth}@{}}
\toprule
Failure mode & Cov. & Crops & Answer & Interpretation \\
\midrule
\parbox[c]{\linewidth}{\centering Missing candidate support\\\textit{Qwen3 \#44}} & $0/1\!\rightarrow\!0/1$ & $10\!\rightarrow\!1$ & D $\rightarrow$ C $\rightarrow$ C & The target is absent from the Stage-I candidates. \\
\parbox[c]{\linewidth}{\centering Misleading crop observation\\\textit{Qwen2.5 \#49}} & $1/1\!\rightarrow\!0/1$ & $2\!\rightarrow\!1$ & C $\rightarrow$ C $\rightarrow$ B & The crop score favors a distractor over the target. \\
\parbox[c]{\linewidth}{\centering Relation error after grounding\\\textit{Qwen3 \#154}} & $2/2\!\rightarrow\!2/2$ & $5\!\rightarrow\!2$ & A $\rightarrow$ B $\rightarrow$ B & Both roles remain covered, but their spatial relation is reversed. \\
\parbox[c]{\linewidth}{\centering Answer error despite coverage\\\textit{InternVL3 \#86}} & $1/1\!\rightarrow\!1/1$ & $2\!\rightarrow\!1$ & A $\rightarrow$ A $\rightarrow$ D & The target box remains covered, but the answer changes after selection. \\
\bottomrule
\end{tabular}
\endgroup
\captionof{table}{Four selected RTP failure cases. Coverage and crop count show
HSAR $\rightarrow$ PSP; answers show GT $\rightarrow$ HSAR $\rightarrow$ RTP.}
\label{tab:failure-modes}
\par\medskip
\centering
\includegraphics[trim=0 0 0 43.2bp,clip,width=.44\textwidth]{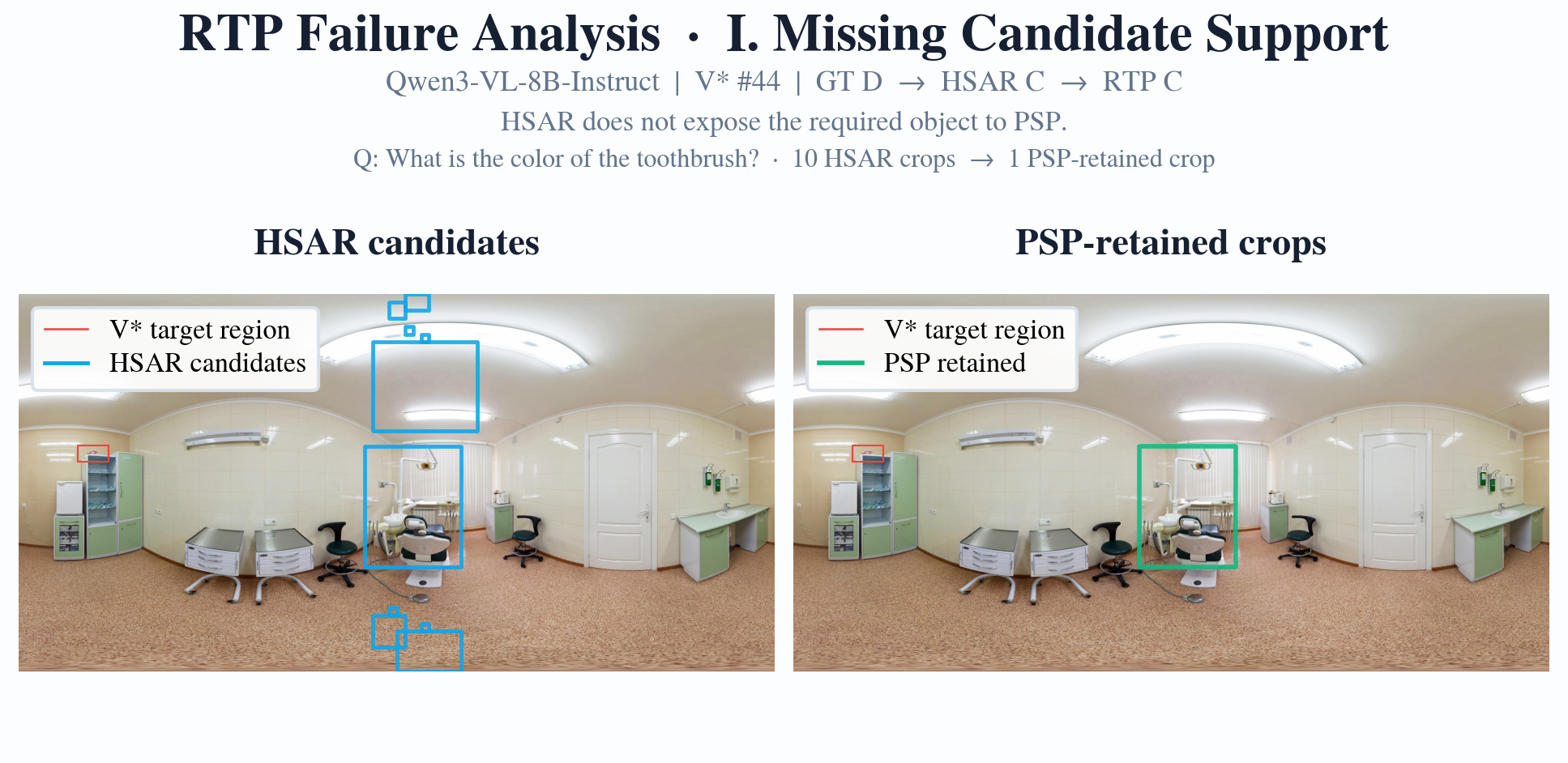}\hspace{.025\textwidth}%
\includegraphics[trim=0 0 0 43.2bp,clip,width=.44\textwidth]{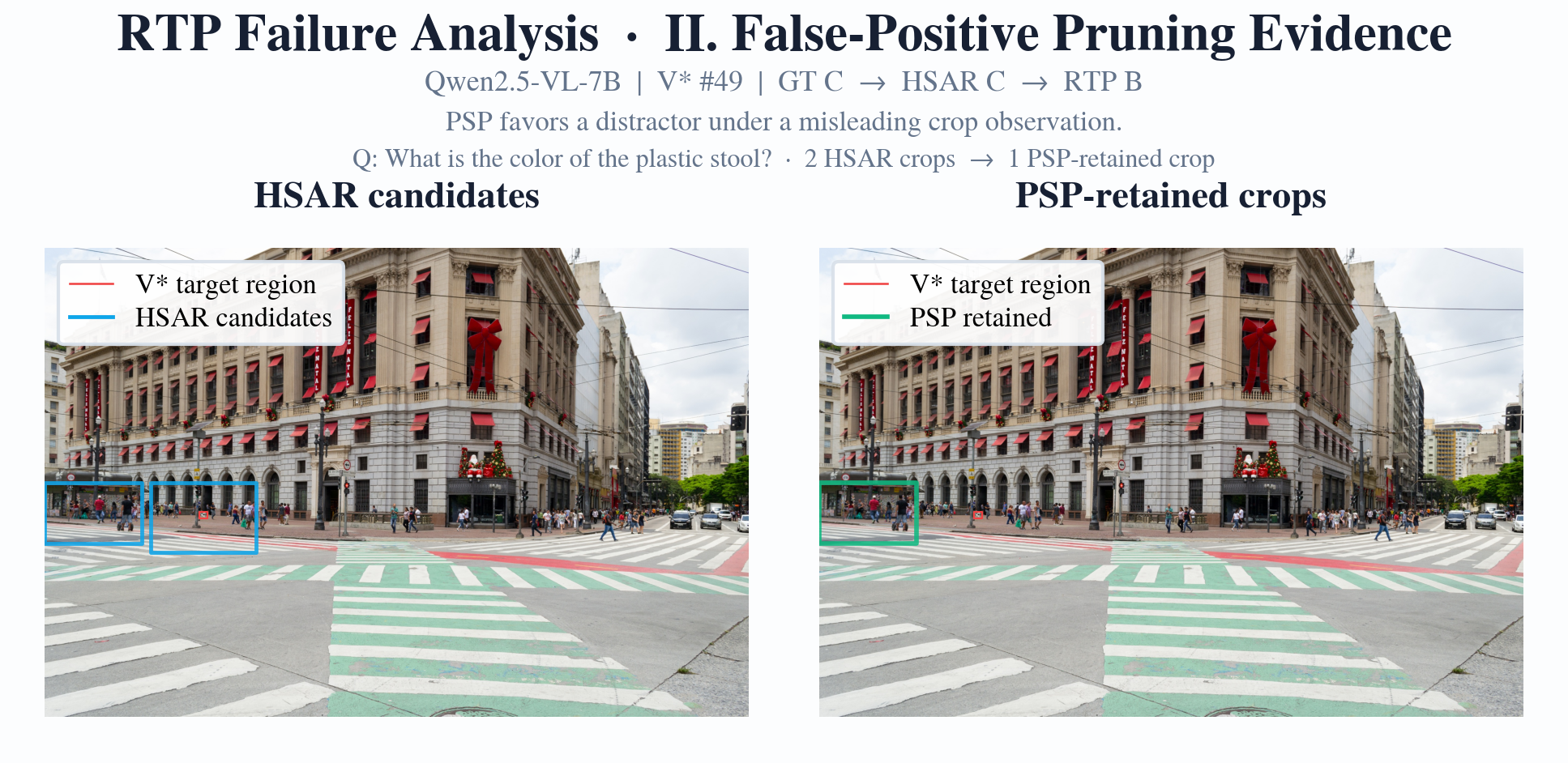}\\
\includegraphics[trim=0 0 0 43.2bp,clip,width=.44\textwidth]{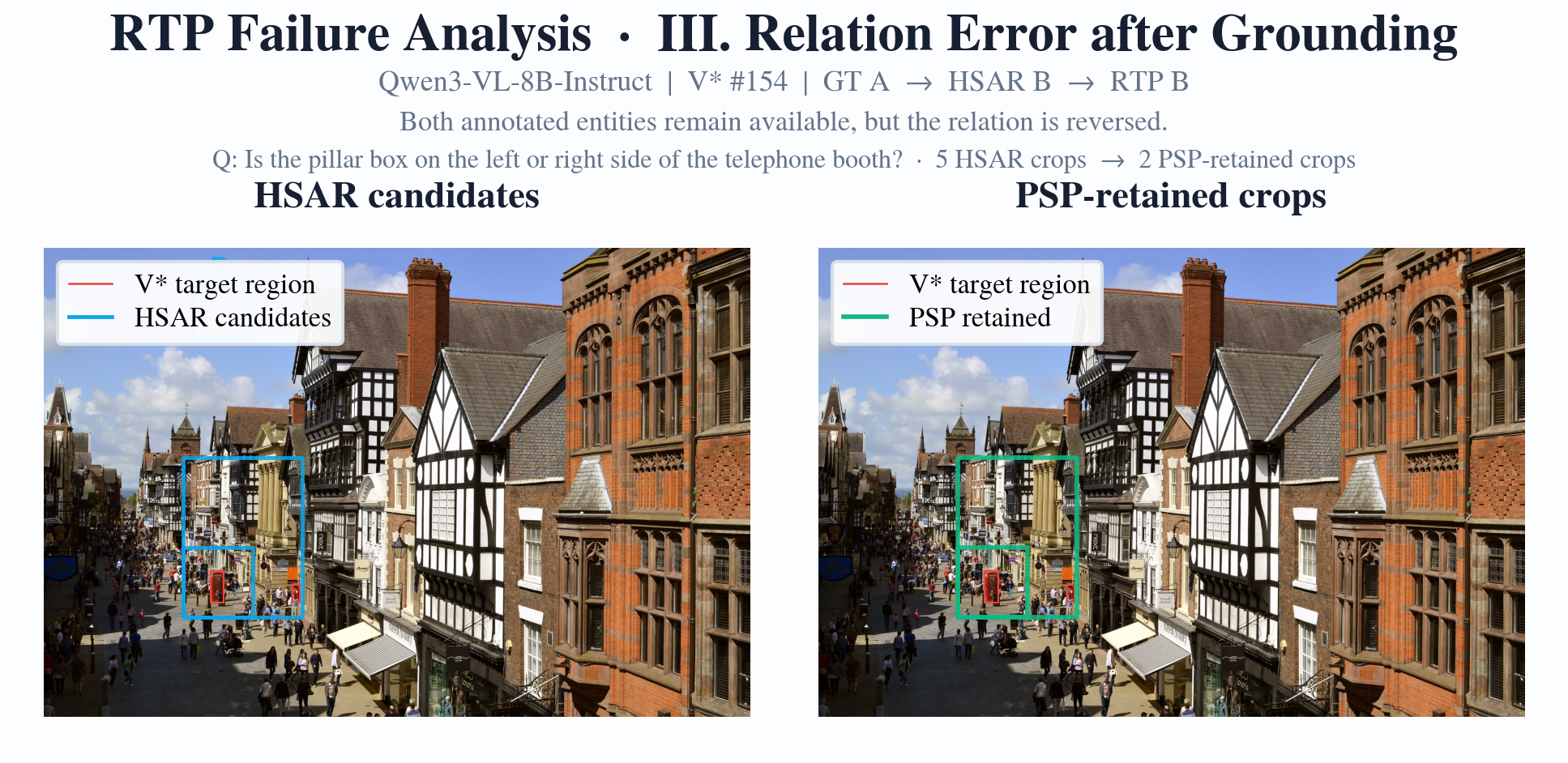}\hspace{.025\textwidth}%
\includegraphics[trim=0 0 0 43.2bp,clip,width=.44\textwidth]{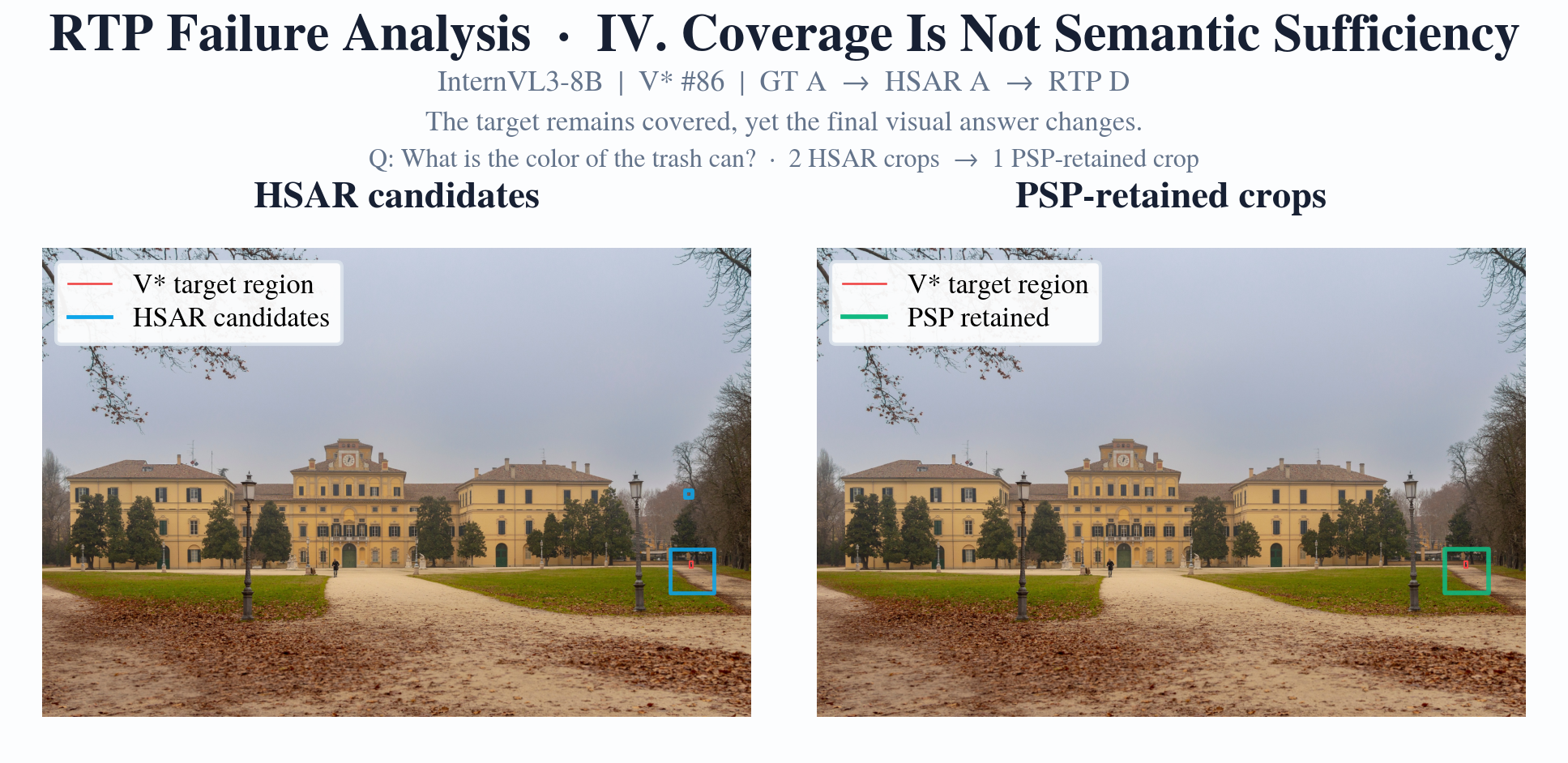}
\captionof{figure}{Four V* failures, following Table~\ref{tab:failure-modes}
from left to right and top to bottom.}
\label{fig:failure-cases}
\end{minipage}
\end{figure*}

\FloatBarrier
\raggedbottom
\setlength{\abovedisplayskip}{5pt plus 2pt minus 2pt}
\setlength{\belowdisplayskip}{5pt plus 2pt minus 2pt}
\section{PSP Theory and Proofs}
\label{sec:psp-theory}
Let $C_r$ be the candidate set for role $r=1,\ldots,R$, with $R\geq1$
and $n_r=|C_r|\geq1$. We count coincident boxes from different roles
separately, even if the renderer later merges them. For finite, strictly positive
evidence odds $B_i$, define
\begin{equation}
Z_n=\frac{n}{n+1},\qquad
a_{r,k}=\frac{1}{Z_{n_r}k(k+1)\binom{n_r}{k}}.
\end{equation}
The nonempty latent witness $W_r\subseteq C_r$ has prior
$\pi_r(W_r)=a_{r,|W_r|}$ and operational posterior
\begin{align}
\widetilde P_r(W\mid\mathcal O_r)
&=\frac{a_{r,|W|}\prod_{i\in W}B_i}{\mathcal Z_r},
\label{eq:supp-posterior}\\
\mathcal Z_r
&=\sum_{\varnothing\ne U\subseteq C_r}
a_{r,|U|}\prod_{i\in U}B_i.\notag
\end{align}
We assume the role posteriors factorize:
$\widetilde P(W\mid\mathcal O)=\prod_{r=1}^{R}\widetilde P_r(W_r\mid\mathcal O_r)$.
For a role-wise packet $A=(A_r)_{r=1}^{R}$, write
$|A|=\sum_{r=1}^{R}|A_r|$.
The role-tagged candidate sets from Stage I remain fixed.

PSP minimizes packet size subject to strict majority coverage.
\begin{equation}
\begin{aligned}
\min_{\{A_r\subseteq C_r\}_{r=1}^{R}}\quad
& \sum_{r=1}^{R}|A_r| \\
\text{s.t.}\quad
& \prod_{r=1}^{R}g_r(A_r)>\frac{1}{2}.
\end{aligned}
\label{eq:supp-psp-objective}
\end{equation}

\paragraph{Lemma 1 (proper finite-witness prior).}
For every $n_r\geq1$, $\pi_r$ is a normalized exchangeable distribution over
the nonempty subsets of $C_r$. If $K_r=|W_r|$, then
\begin{equation}
\mathbb E[K_r]=\frac{n_r+1}{n_r}
\left(\mathcal H_{n_r+1}-1\right)=\Theta(\log(n_r+1)),
\end{equation}
where $\mathcal H_j$ is the $j$th harmonic number.

\paragraph{Proof.}
The telescoping identity $1/[k(k+1)]=1/k-1/(k+1)$ yields
\begin{equation}
\sum_{k=1}^{n_r}\frac{1}{k(k+1)}=\frac{n_r}{n_r+1}=Z_{n_r}.
\end{equation}
There are $\binom{n_r}{k}$ subsets of size $k$, so the prior has total mass one.
The mean follows from $\mathbb E[K_r]=Z_{n_r}^{-1}\sum_{k=1}^{n_r}1/(k+1)$.
Relabeling candidates preserves the prior and relabels the posterior with its odds.

\paragraph{Lemma 2 (coverage and monotonicity).}
For $A_r\subseteq C_r$, define
$g_r(A_r)=\widetilde P_r(W_r\subseteq A_r\mid\mathcal O_r)$ and the elementary symmetric
polynomial
\begin{equation}
e_k(B_{A_r})=\sum_{\substack{U\subseteq A_r\\|U|=k}}
\prod_{i\in U}B_i.
\end{equation}
Then
\begin{equation}
g_r(A_r)=\frac{1}{\mathcal Z_r}
\sum_{k=1}^{|A_r|}a_{r,k}e_k(B_{A_r}).
\label{eq:supp-coverage}
\end{equation}
Here $\mathcal Z_r=\sum_{k=1}^{n_r}a_{r,k}e_k(B_{C_r})$ is evaluated on the
complete domain and is independent of $A_r$. Consequently, $g_r(\varnothing)=0$,
$g_r(C_r)=1$, and $g_r$ is strictly
increasing under proper set inclusion.

\paragraph{Proof.}
Summing Eq.~\ref{eq:supp-posterior} over nonempty witnesses contained in $A_r$
and grouping by witness cardinality gives Eq.~\ref{eq:supp-coverage}. The
boundary values follow because witnesses are nonempty subsets of $C_r$. If
$A_r\subsetneq A'_r$, choose $j\in A'_r\setminus A_r$. The newly covered
singleton witness has mass
$\widetilde P_r(\{j\}\mid\mathcal O_r)=a_{r,1}B_j/\mathcal Z_r>0$, proving strict
monotonicity.

Let $\Omega(A)=\{W:W_r\subseteq A_r\ \text{for all }r\}$. Factorization gives
\begin{equation}
\widetilde P(\Omega(A)\mid\mathcal O)=\prod_{r=1}^{R}g_r(A_r)=:G(A).
\label{eq:supp-joint}
\end{equation}
Thus the PSP constraint under this posterior is
$G(A)>\widetilde P(\Omega(A)^c\mid\mathcal O)=1-G(A)$, equivalently $G(A)>1/2$.

\paragraph{Proposition 1 (fixed-cardinality optimality).}
For $1\leq k\leq n_r$, the top $k$ crops by evidence odds maximize
$g_r(A_r)$ over $|A_r|=k$. The maximizer is unique for $k=n_r$ and,
for $k<n_r$, whenever the $k$th largest odds exceed the $(k+1)$th.

\paragraph{Proof.}
The denominator in Eq.~\ref{eq:supp-coverage} is fixed. Let $x$ and $y$
be selected and unselected odds with $y\geq x$, and let $T$ list the
other $k-1$ selected odds. For $1\leq j\leq k$,
\begin{equation}
e_j(T,y)-e_j(T,x)=(y-x)e_{j-1}(T)\geq0.
\end{equation}
Since $e_0(T)=1$ and all $a_{r,j}>0$, the exchange preserves coverage
when $x=y$ and increases it when $y>x$. Repeated exchanges yield the
top-$k$ prefix $T_{r,k}$. A strict gap at the boundary gives a unique
maximizer. Ties at the boundary allow multiple maximizers. For $k=n_r$,
the only choice is $C_r$.

\paragraph{Theorem 1 (global minimality).}
Index the roles arbitrarily and write $g_r(k)=g_r(T_{r,k})$. Let
$N_0=0$ and $N_r=\sum_{t=1}^{r}n_t$. Define
\begin{equation}
D_0(K)=
\begin{cases}
1,&K=0,\\
0,&K\ne0.
\end{cases}
\end{equation}
For $r=1,\ldots,R$, set $D_r(K)=0$ whenever
$K\notin\{r,\ldots,N_r\}$, and otherwise define
\begin{equation}
D_r(K)=
\max_{\substack{1\leq k\leq n_r\\ r-1\leq K-k\leq N_{r-1}}}
\left\{D_{r-1}(K-k)g_r(k)\right\}.
\label{eq:supp-dp}
\end{equation}
For $K\in\{R,\ldots,N_R\}$,
\begin{equation}
D_R(K)=
\max_{\substack{\varnothing\ne A_r\subseteq C_r\ \forall r\\\sum_r|A_r|=K}}G(A).
\label{eq:supp-fixed-budget}
\end{equation}
Backtracking from
\begin{equation}
K^\star=\min\{K\in\{R,\ldots,N_R\}:D_R(K)>1/2\}
\end{equation}
returns a minimum-cardinality solution to Eq.~\ref{eq:supp-psp-objective}
that maximizes $G$ among packets of size $K^\star$. We break remaining
ties lexicographically.

\paragraph{Proof.}
By Proposition~1 and role factorization, the top-$k_r$ prefixes maximize
$G$ for any fixed allocation $(k_1,\ldots,k_R)$ with $1\leq k_r\leq n_r$. The recurrence in
Eq.~\ref{eq:supp-dp} considers every feasible split of $K$ between role
$r$ and the preceding roles. Induction on $r$ then gives
Eq.~\ref{eq:supp-fixed-budget}. Each role receives at least one crop.
Since all odds are positive, only unreachable states have value zero.

The full packet has $G=1$, so $K^\star$ exists. No smaller budget can
meet the strict majority constraint, and backtracking recovers a packet
with $G=D_R(K^\star)$.

\paragraph{Corollary 1 (role-wise posterior certificate).}
Since $g_r\in[0,1]$, $G(A)\leq\min_r g_r(A_r)$. Thus
$G(A)>1/2$ implies $g_r(A_r)>1/2$ for every role.
\paragraph{Corollary 2 (forced singleton roles).}
If $C_r=\{c_r\}$, the only possible witness is $\{c_r\}$, so $g_r(A_r)$
is one if $c_r\in A_r$ and zero otherwise. Every feasible packet contains
$c_r$. When all roles are singletons, the full packet is the unique
feasible choice and PSP can skip all isolated observations.

\paragraph{Corollary 3 (candidate-space Pareto optimality).}
No packet $A'$ can satisfy both $|A'|\leq|A^\star|$ and
$G(A')\geq G(A^\star)$ with at least one strict inequality.

\paragraph{Proof.}
If $|A'|<|A^\star|$, then $G(A')\geq G(A^\star)>1/2$ contradicts the minimum
feasible cardinality in Theorem~1. If the cardinalities are equal, strict
dominance requires $G(A')>G(A^\star)$, contradicting the fixed-cardinality
optimality in Eq.~\ref{eq:supp-fixed-budget}.

\paragraph{Complexity.}
After sorting the odds for each role, we can update the elementary
symmetric polynomials for all prefixes in $O(\sum_r n_r^2)$ arithmetic.
For $N=N_R$, the number of transitions in Eq.~\ref{eq:supp-dp} is at most
\begin{equation}
\sum_{r=1}^{R}n_r\left(1+\sum_{t<r}n_t\right)=O(N^2).
\end{equation}
Excluding sorting, the incremental algorithm takes $O(\sum_r n_r^2+N^2)$
arithmetic. The reference implementation recomputes the prefix polynomials
in $O(\sum_r n_r^3)$ and uses $O(N^2)$ role-allocation transitions.

%% file: appendices/complete_locator_prompt.tex
\subsection{Role-Extraction Prompt}
\label{app:complete-locator-prompt}
The full instruction with all examples is supplied as
\texttt{prompts/locator\_prompt.txt} in the source package.
We replace \texttt{\{input\_text\}} with the question stem.
The following examples show the required output for an attribute question
and a relation question.
\begin{Verbatim}
You are a dataset-agnostic entity phrase extractor for visual localization. Read ONLY the question text below and output the visual referent phrase(s) that must be localized before a second-stage vision-language model can answer.

Goal:
- Extract the answer-bearing visual referent: the object, object part, person, region, mark, text, or compared objects that the question is about.
- The output should be precise enough to find the intended instance in an image, but it should not include candidate answers or properties that the second-stage model must infer after localization.

General rules:
1. Never use answer choices. If the input question text itself contains alternatives, discard alternatives when they are candidate answers rather than localization clues.
2. Keep modifiers that identify the target instance: color, size, material, owner, compound noun modifiers, body parts, clothing, accessories, local context, and phrases such as "with ...", "in ...", "on ...", "holding ...", "wearing ...".
3. Remove the attribute being asked for when it is the unknown answer: color, material, pose, breed, species/kind/type, number/count, shape, text content, brand/name, direction, distance/depth order, action/state, etc.
4. Preserve natural phrase order. Prefer "yellow backpack", "woman's scarf", "person in orange", "red car". Do not rewrite into artificial forms such as "backpack with yellow color".
5. If a question compares or relates multiple visual referents, output each referent separately and remove only the comparison/relation words.
6. If the question asks for content printed/written/displayed/on an object, localize the answer-bearing mark/text/number/logo/character with its support object as context, for example "text on sign" or "number on jersey".
7. If the question asks about an object part or possession, localize the part/possession phrase, for example "woman's scarf", "bottle cap", "body of bucket", "kid's hair".

Common question patterns:
- "What is the color/material/pose/breed/shape of X?" -> output X only.
- "What kind/type of object/animal/person is in/on/near Y?" -> output "object/animal/person in/on/near Y".
- "Is the color/material of X A or B?" -> output X only.
- "Is X red or white?", "Does X have two or three colors?" -> output X only.
- "Does the kid have curly hair or straight hair?" -> output "kid's hair".
- "How many X are in/on/near Y?" -> output "X in/on/near Y".
- "What text/logo/number/character is on X?" -> output "text/logo/number/character on X".
- "Is X left/right/above/below/behind/in front of Y?" -> output X, Y.
- "Which is closer/farther/larger/smaller, X or Y?" -> output X, Y.

Examples:
Question: What is the material of the glove?
<FINAL_OUTPUT>glove</FINAL_OUTPUT>

Question: What is the color of the woman's scarf?
<FINAL_OUTPUT>woman's scarf</FINAL_OUTPUT>

Question: What is the color of the plastic stool?
<FINAL_OUTPUT>plastic stool</FINAL_OUTPUT>

Question: What is the color of the body of the bucket?
<FINAL_OUTPUT>body of bucket</FINAL_OUTPUT>

Question: What is the pose of the woman with yellow backpack?
<FINAL_OUTPUT>woman with yellow backpack</FINAL_OUTPUT>

Question: Is the color of the motorcycle orange or green?
<FINAL_OUTPUT>motorcycle</FINAL_OUTPUT>

Question: Is the flag red or white?
<FINAL_OUTPUT>flag</FINAL_OUTPUT>

Question: Is the flag blue and yellow or red and yellow?
<FINAL_OUTPUT>flag</FINAL_OUTPUT>

Question: Does the flag have two or three colors?
<FINAL_OUTPUT>flag</FINAL_OUTPUT>

Question: Does the kid have curly hair or straight hair?
<FINAL_OUTPUT>kid's hair</FINAL_OUTPUT>

Question: How many people are in the oil painting?
<FINAL_OUTPUT>people in oil painting</FINAL_OUTPUT>

Question: What kind of animal is on the blue sail?
<FINAL_OUTPUT>animal on blue sail</FINAL_OUTPUT>

Question: What number is on the player's jersey?
<FINAL_OUTPUT>number on player's jersey</FINAL_OUTPUT>

Question: What is written on the sign held by the man?
<FINAL_OUTPUT>text on sign held by man</FINAL_OUTPUT>

Question: Is the red car on the left or right side of the police car?
<FINAL_OUTPUT>red car, police car</FINAL_OUTPUT>

Question: Is the person with white trousers on the left or right side of the person in blue?
<FINAL_OUTPUT>person with white trousers, person in blue</FINAL_OUTPUT>

Question: Which one is closer to the camera, the black vehicle or the silver vehicle?
<FINAL_OUTPUT>black vehicle, silver vehicle</FINAL_OUTPUT>

Output rules:
1. Output only one line enclosed by <FINAL_OUTPUT> and </FINAL_OUTPUT>.
2. Separate multiple entities with ", ".
3. Use lowercase.
4. Remove only leading articles (a, an, the). Do not remove possessives or useful prepositions inside a phrase.
5. Never output generic standalone words like "color", "material", "pose", "left", "right", "side", or "choice".

Question: {input_text}
\end{Verbatim}
\begin{Verbatim}
You are a dataset-agnostic entity phrase extractor for visual localization. Read ONLY the question text below and output the visual referent phrase(s) that must be localized before a second-stage vision-language model can answer.

Goal:
- Extract the answer-bearing visual referent: the object, object part, person, region, mark, text, or compared objects that the question is about.
- The output should be precise enough to find the intended instance in an image, but it should not include candidate answers or properties that the second-stage model must infer after localization.

General rules:
1. Never use answer choices. If the input question text itself contains alternatives, discard alternatives when they are candidate answers rather than localization clues.
2. Keep modifiers that identify the target instance: color, size, material, owner, compound noun modifiers, body parts, clothing, accessories, local context, and phrases such as "with ...", "in ...", "on ...", "holding ...", "wearing ...".
3. Remove the attribute being asked for when it is the unknown answer: color, material, pose, breed, species/kind/type, number/count, shape, text content, brand/name, direction, distance/depth order, action/state, etc.
4. Preserve natural phrase order. Prefer "yellow backpack", "woman's scarf", "person in orange", "red car". Do not rewrite into artificial forms such as "backpack with yellow color".
5. If a question compares or relates multiple visual referents, output each referent separately and remove only the comparison/relation words.
6. If the question asks for content printed/written/displayed/on an object, localize the answer-bearing mark/text/number/logo/character with its support object as context, for example "text on sign" or "number on jersey".
7. If the question asks about an object part or possession, localize the part/possession phrase, for example "woman's scarf", "bottle cap", "body of bucket", "kid's hair".

Common question patterns:
- "What is the color/material/pose/breed/shape of X?" -> output X only.
- "What kind/type of object/animal/person is in/on/near Y?" -> output "object/animal/person in/on/near Y".
- "Is the color/material of X A or B?" -> output X only.
- "Is X red or white?", "Does X have two or three colors?" -> output X only.
- "Does the kid have curly hair or straight hair?" -> output "kid's hair".
- "How many X are in/on/near Y?" -> output "X in/on/near Y".
- "What text/logo/number/character is on X?" -> output "text/logo/number/character on X".
- "Is X left/right/above/below/behind/in front of Y?" -> output X, Y.
- "Which is closer/farther/larger/smaller, X or Y?" -> output X, Y.

Examples:
Question: What is the material of the glove?
<FINAL_OUTPUT>glove</FINAL_OUTPUT>

Question: What is the color of the woman's scarf?
<FINAL_OUTPUT>woman's scarf</FINAL_OUTPUT>

Question: What is the color of the plastic stool?
<FINAL_OUTPUT>plastic stool</FINAL_OUTPUT>

Question: What is the color of the body of the bucket?
<FINAL_OUTPUT>body of bucket</FINAL_OUTPUT>

Question: What is the pose of the woman with yellow backpack?
<FINAL_OUTPUT>woman with yellow backpack</FINAL_OUTPUT>

Question: Is the color of the motorcycle orange or green?
<FINAL_OUTPUT>motorcycle</FINAL_OUTPUT>

Question: Is the flag red or white?
<FINAL_OUTPUT>flag</FINAL_OUTPUT>

Question: Is the flag blue and yellow or red and yellow?
<FINAL_OUTPUT>flag</FINAL_OUTPUT>

Question: Does the flag have two or three colors?
<FINAL_OUTPUT>flag</FINAL_OUTPUT>

Question: Does the kid have curly hair or straight hair?
<FINAL_OUTPUT>kid's hair</FINAL_OUTPUT>

Question: How many people are in the oil painting?
<FINAL_OUTPUT>people in oil painting</FINAL_OUTPUT>

Question: What kind of animal is on the blue sail?
<FINAL_OUTPUT>animal on blue sail</FINAL_OUTPUT>

Question: What number is on the player's jersey?
<FINAL_OUTPUT>number on player's jersey</FINAL_OUTPUT>

Question: What is written on the sign held by the man?
<FINAL_OUTPUT>text on sign held by man</FINAL_OUTPUT>

Question: Is the red car on the left or right side of the police car?
<FINAL_OUTPUT>red car, police car</FINAL_OUTPUT>

Question: Is the person with white trousers on the left or right side of the person in blue?
<FINAL_OUTPUT>person with white trousers, person in blue</FINAL_OUTPUT>

Question: Which one is closer to the camera, the black vehicle or the silver vehicle?
<FINAL_OUTPUT>black vehicle, silver vehicle</FINAL_OUTPUT>

Output rules:
1. Output only one line enclosed by <FINAL_OUTPUT> and </FINAL_OUTPUT>.
2. Separate multiple entities with ", ".
3. Use lowercase.
4. Remove only leading articles (a, an, the). Do not remove possessives or useful prepositions inside a phrase.
5. Never output generic standalone words like "color", "material", "pose", "left", "right", "side", or "choice".

Question: {input_text}
\end{Verbatim}